\documentclass[11pt,reqno]{amsart}
\usepackage[T1]{fontenc}
\usepackage{lmodern,microtype}
\usepackage[a4paper,left=27mm,right=27mm,top=25mm,bottom=27mm]{geometry}
\usepackage{amsmath,amssymb,mathtools,mathrsfs}
\usepackage{graphicx,booktabs,longtable,tabularx,array,enumitem,float,placeins}
\usepackage{algorithm,algpseudocode}
\usepackage{xcolor}
\usepackage{enumitem}
\usepackage[colorlinks=true,linkcolor=black,citecolor=black,urlcolor=black]{hyperref}
\usepackage[capitalise,nameinlink,noabbrev]{cleveref}
\numberwithin{equation}{section}
\mathtoolsset{showonlyrefs}
\newtheorem{theorem}{Theorem}[section]
\newtheorem{lemma}[theorem]{Lemma}
\newtheorem{proposition}[theorem]{Proposition}
\newtheorem{corollary}[theorem]{Corollary}
\theoremstyle{definition}
\newtheorem{assumption}{Assumption}

\theoremstyle{remark}
\newtheorem*{remark}{Remark}
\newtheorem{Problem}{Problem}

\newcommand{\bR}{\mathbb{R}}

\newcommand{\bP}{\mathbb{P}}
\newcommand{\bQ}{\mathbb{Q}}

\newcommand{\bW}{\mathbb{W}}

\newcommand{\mcal}[1]{\mathcal{#1}}
\newcommand{\E}{\mathbb E}
\newcommand{\Law}{\mathcal L}
\newcommand{\D}{\mathcal D}
\newcommand{\KL}{\operatorname{KL}}

\newcommand{\eps}{\epsilon}
\newcommand{\be}{b_\epsilon}
\newcommand{\bh}{\widehat b_{\epsilon,\D}}

\newcommand{\ve}{\nu_{\D}^{\epsilon,h}}
\newcommand{\re}{\rho^{\epsilon,h}}
\newcommand{\sbb}{\text{Schr{\"o}dinger Bridge }}

\setlist[enumerate]{leftmargin=*,itemsep=3pt,topsep=5pt}
\setlist[itemize]{leftmargin=*,itemsep=3pt,topsep=5pt}
\allowdisplaybreaks[1]
\title[TRAINING-FREE SCHR\"ODINGER BRIDGE DATA GENERATION]{Training-Free Schr\"odinger Bridge Data Generation:\\A Convergence Analysis}
\author[Hui Sun ]{Hui Sun}
\address{Department of Financial and Actuarial Mathematics, School of Mathematics and Physics, Xi’an Jiaotong-Liverpool University, Suzhou 215123}
\email{Hui.Sun@xjtlu.edu.cn.}
\thanks{The author is supported by the Research Development Fund (RDF) Xi’an Jiaotong-Liverpool University (XJTLU), No.: RDF-24-02-029}
\date{}
\hypersetup{pdftitle={Blank AMS Manuscript for Schrodinger Bridge Convergence},pdfauthor={Hui Sun}}

\begin{document}
\begin{abstract}
We establish convergence proof for a training-free Schr\"odinger--F\"ollmer sampler that generates samples from an unknown target distribution using only a fixed dataset. The analysis faces two major challenges: the target-to-Gaussian density ratio may not be bounded away from zero, and reusing the same data throughout the Euler scheme introduces dependence between the empirical drift and the numerical trajectories. We address these difficulties through Gaussian-mixture regularization and Girsanov-based relative-entropy arguments. Under Lipschitz regularity and a Gaussian-tail density bound, without requiring compact support or a uniformly positive density ratio, we derive explicit Wasserstein error bounds that quantify the statistical, regularization, and time-discretization errors. Our results establish first-order Euler convergence for the population dynamics with fixed regularization and provide convergence rates to the original target distribution over the full time interval. Numerical experiments further support the theoretical findings.
\mbox{}
\end{abstract}
\maketitle
\tableofcontents

\section{Introduction}\label{sec:introduction}
Generating samples from complex probability distributions is a fundamental task in statistics and machine learning, with important applications in inference, prediction, and generative modeling. When the target density is known, classical methods such as acceptance--rejection sampling and Markov chain Monte Carlo (MCMC) can be employed. Alternatively, the Schr\"odinger--F\"ollmer sampler \cite{sb13,sb14} constructs a diffusion process that transports a Dirac measure to the target distribution over a finite time horizon, without relying on ergodicity. In practice, however, the target density is often unknown and only a finite collection of samples is available. Data-driven sampling methods typically involve two stages: first, a function associated with the target distribution, such as its score or drift, is learned from data; second, new samples are generated using the estimated function. Although score-based diffusion models have achieved remarkable success, particularly in image generation, their training and iterative sampling procedures over a long time horizon can be computationally expensive. 

To address this limitation, a class of methods inspired by the Schr{\"o}dinger bridge problem \cite{leonard1,sb8,sb9,sb11,sb12,sb13} has been proposed, allowing data generation to take place over a fixed finite time horizon $T$. In essence, the Schr{\"o}dinger bridge problem is an entropy-regularized optimal transport problem in which an optimal policy (control) is sought to transport a prescribed initial distribution to a target distribution within a fixed time horizon. However, training Schr{\"o}dinger bridge data generators is often computationally expensive, as many existing approaches rely on iterative proportional fitting (IPF) algorithms and repeated neural-network training \cite{sb1,sb2,sb3,sb4}.

More recently, a purely Monte Carlo-based Schr{\"o}dinger--F{\"o}llmer bridge data generator was proposed in \cite{sb10}, while related sample-based approaches have been developed in \cite{sb11,pham1}. A convergence analysis of a related plug-in estimator for Schr{\"o}dinger bridges was established in \cite{pooladianNilesWeed2025} under certain assumptions on the target distribution. The data generator proposed in \cite{sb10} is purely data-driven, training-free, and derivative-free in the sense that it does not require derivatives of the unknown target density. This method has also demonstrated effectiveness in image generation, while \cite{pham1} presents applications to time-series generation. In \cite{sun2026ensemble}, a nonlinear filter named the Ensemble Schr{\"o}dinger Bridge Filter is developed by leveraging this one-step data generator in a sequential filtering framework. The proposed filter achieves competitive performance compared with the particle filter and the ensemble Kalman filter in low-dimensional settings. With the incorporation of localization techniques, it also demonstrates promising filtering performance in higher-dimensional problems.

In this work, we establish convergence guarantees for the data-driven Schr\"odinger--F\"ollmer sampling scheme proposed in \cite{sb10} using a regularization approach. The analysis presents two main difficulties. First, the Schr\"odinger--F\"ollmer drift may fail to satisfy the Lipschitz conditions required by standard SDE convergence analysis, since the target-to-Gaussian density ratio is not assumed to be bounded away from zero. Motivated by \cite{sb14}, we address this issue by regularizing the target distribution through a mixture with the standard Gaussian distribution, thereby introducing a strictly positive lower bound in the denominator of the drift representation. Second, the same target samples are reused to estimate the drift at every Euler step, creating dependence between the empirical drift and the numerical solution and preventing a direct application of standard Monte Carlo error estimates. To address this difficulty, inspired by the relative-entropy approach in \cite{chenChewiEtAl2023, pooladianNilesWeed2025}, we employ a Girsanov-based argument to compare the empirical and population dynamics under a reference process independent of the dataset, followed by coupling estimates to control the terminal distribution error. Combining these estimates with the regularization error gives the Wasserstein bounds in Theorem 3.1.

The main contributions of this work are summarized as follows:
\begin{enumerate}
    \item \textit{Convergence for target distributions with unbounded support.} We establish convergence under suitable regularity and moment assumptions without requiring compact support of the target distribution or a uniform positive lower bound on its density ratio with respect to the Gaussian reference measure.

    \item \textit{Analysis of the data-driven sampling scheme.} We develop a convergence analysis that explicitly accounts for the dependence arising from reusing the same Monte Carlo samples throughout the Euler discretization, rather than assuming independent drift estimation errors at successive time steps.

    \item \textit{Quantitative convergence guarantees.} We derive error bounds separating the finite-sample estimation error, regularization bias, and time-discretization error, allowing these contributions to be controlled jointly.

    \item \textit{Convergence over the full time interval.} The regularized framework provides convergence guarantees up to the terminal time $t=1$, without introducing an early stopping time $\tau<1$, and establishes convergence towards the original target distribution as the regularization parameter vanishes.
\end{enumerate}

Our literature review finds that convergence analyses of Schr\"odinger--F\"ollmer samplers have also been developed in \cite{sb14,linWangZhang2026}. In particular, Jiao et al.~\cite{sb14} establish non-asymptotic Wasserstein error bounds without requiring strong convexity, while Lin et al.~\cite{linWangZhang2026} obtain higher-order convergence rates using stochastic Runge--Kutta schemes. Their main convergence results consider target distributions whose density ratios relative to a Gaussian reference measure are available for evaluation, possibly up to a normalization constant. In this setting, Monte Carlo approximations of the drift can be constructed using samples from the known Gaussian reference distribution, which simplifies the statistical error analysis. In contrast, we consider the setting where the target density is unknown and only a fixed dataset sampled from the target distribution is available. The same dataset is reused throughout the Euler scheme, introducing additional dependence between the drift estimator and the numerical states.

The work most closely related to ours is \cite{pooladianNilesWeed2025}. In the F\"ollmer setting, their empirical drift has the same form as the unregularized estimator considered here. Their analysis assumes that the target is supported on a bounded subset of a smooth submanifold and studies the numerical dynamics up to a time $\tau<1$. We instead consider absolutely continuous target distributions that may have unbounded support. Under Assumption 1, we derive Wasserstein error bounds for the terminal Euler law $t=1$.

The remainder of the paper is organized as follows. Section 2 introduces the notation, assumptions, and necessary background, followed by the formulation of the regularized problem and the corresponding numerical algorithm. Section 3 presents the main convergence theorem, together with the supporting lemmas and their proofs. Section 4 provides numerical experiments to validate the theoretical findings and illustrate the convergence behavior of the proposed method. Finally, Section 5 concludes the paper with a discussion of the results and possible directions for future research.

\section{The Schr\"odinger bridge problem and the data generator}\label{sec:bridge}

\subsection{Notation and target assumptions}
In this section, we introduce notation and assumptions needed for the proofs. 
\begin{enumerate}[label=\roman*)]
    \item We denote by $\mu_G$ the standard Gaussian measure on $\bR^d$ with density $\varphi(x)=(2 \pi)^{-d/2} e^{-|x|^2/2}$. We use $\mcal{L}_{\text{Leb}}(\bR^d)$ to denote the Lebesgue measure on $\bR^d$. 
    
    \item For $r>0$, we write $\varphi_r$ for the density of $N(0, r I_d)$ and we denote the heat semigroup by
    \begin{align}
        P_r f(x)= \E[f(x+\sqrt{r}G)], \quad G \sim \mu_G, \quad P_0f=f.
    \end{align}

    \item Unless stated otherwise, we use $\mu << \mcal{L}_{\text{Leb}}$ to denote the target data distribution and use $p$ to denote its density function. We write $g=p/\varphi$ for the density ratio.

    \item The Wasserstein distance $W_2(\mu,\nu)$ on $\mcal{P}_2(\bR^d)$ is given by: 
    \begin{align}
        W_2(\mu,\nu):=\inf_{\gamma \in \Gamma(\mu, \nu)} \Big( \int_{\bR^d \times \bR^d} |z_1-z_2|^2 \gamma(dz_1, dz_2) \Big)^{\frac{1}{2}}
    \end{align}
    where $\Gamma(\mu, \nu)$ is the set of all couplings between $\mu,\nu \in \mcal{P}_2(\bR^d)$ whose marginals are given by $\mu,\nu$. And $\mcal{P}_2(\bR^d):=\lbrace \mu \in \mcal{P}(\bR^d)| \int |z|^2 \mu(dz) < \infty \rbrace$ the space of probability measures with finite second moment. 
    \item We define the relative entropy between two probability measures $\bP$ and $\bQ$, $\bP <<\bQ$ to be 
    \begin{align}
        \KL(\bP||\bQ)= \int \log\left(\frac{d\bP}{d\bQ}\right)d\bP
    \end{align}
    and infinity otherwise. 
    \item For vectors $u,v\in\bR^d$, $u\cdot v=\langle u,v\rangle$ denotes the Euclidean inner product and $|u|=(u\cdot u)^{1/2}$ its norm. For a differentiable vector field $b:\bR^d\to\bR^d$, we write $Db=D_xb$ for its Jacobian, with $(Db)_{ij}=\partial_{x_j}b_i$. We use $\|A\|_{\mathrm{op}}$ and $\|A\|_F$ for the operator and Frobenius norms of a matrix $A$, respectively; in particular, $\|Db\|_F^2=\sum_{i,j=1}^d|\partial_{x_j}b_i|^2=\operatorname{tr}(Db(Db)^\top)$. The Laplacian of a vector field is applied component-wise. Stochastic integrals of vector-valued integrands against $d$-dimensional Brownian motion are understood using the Euclidean inner product.
\end{enumerate}
We also provide a table summarizing all the notations and important symbols introduced later in the paper for analysis in the appendix for convenience. Next, we introduce the standing assumptions used for subsequent analysis.

\begin{assumption}\label{ass:target}
\leavevmode\par
\begin{enumerate}
    \item[(A1)]  Assume that $g \in \mcal{C}^1(\bR^d)$, and that there exists $L>0$ such that for $\phi=g, \nabla g$: 
    \begin{align}
        |\phi(x)-\phi(y)| \leq L |x-y|, \qquad x, y \in \bR^d.
    \end{align}
    \item[(A2)] For a finite $K_1>0$: 
    \begin{align}
        p(x)e^{|x|^2} \leq K_1 (1+|x|), \qquad x \in \bR^d. 
    \end{align}
\end{enumerate}
\end{assumption}
\begin{remark}
    Assumption (A2) is a pointwise Gaussian-tail bound, not merely a finite-moment condition: $p(x)\le K_1(1+|x|)e^{-|x|^2}$. It implies all polynomial moments and $\E_\mu e^{|Z|^2/2}<\infty$, with bounds depending only on $d,K_1$. 
\end{remark}
\subsection{Background}
The goal of the \sbb problem is to find a path measure $\bP \in \mcal{P}(\Omega)$ such that it interpolates (via a stochastic process) the Dirac\footnote{Note that we only consider the case where the ensemble started from a singleton. A more general formulation can be found in \cite{leonard1}} measure $\delta_0 \in \mcal{P}_2(\bR^d)$ and the target distribution $\mu \in \mcal{P}(\bR^d)$ which minimizes the relative entropy loss with respect to the Wiener measure (\cite{sb8, pham1,pavon1}). 

The problem is formulated as follows:
\begin{Problem}
	Let $\Omega:=C([0,T]; \bR^d)$ which is the space of continuous function on time interval $[0,T]$. Let $X: [0,T] \times \Omega \rightarrow \bR^d$ be a stochastic process and $X_t(\omega)$ the corresponding canonical process with $X_0(\omega)=0$. Let $\mathbb{W} \in \mcal{P}(\Omega)$ be the Wiener measure. The goal is to find a probability measure $\bP \in \mcal{P}(\Omega)$ which minimizes the following loss function:
\begin{align}
\KL(\bP | \bW)=
\begin{cases}
    \int \ln \frac{d\bP}{d \bW} d\bP , \ \ \text{if } \bP << \bW \\ 
    \infty , \ \ \  \ \ \  \text{Otherwise}
\end{cases}
\end{align}
subject to the constraint $\bP(X_T):=\bP \circ X^{-1}_T = \mu$ with $\mu \in \mcal{P}(\bR^d)$ a given target distribution. 
\end{Problem}

Equivalently, such problem can be casted in a stochastic control problem \cite{sb8} \cite{pham1}. It is known by the Girsanov's theorem that when $\mathbb{P} << \mathbb{W}$ and $\KL(\bP\|\bW)<\infty$, one can associate to $\bP$  an adapted process $\lbrace \alpha_t \rbrace_{0\leq t \leq T}$ with $\E^{\bP}[\int^T_0 |\alpha_t|^2 dt] < \infty$ such that 
\begin{align}
	\ln \frac{d \bP}{d \mathbb{W}} \bigg |_{\mcal{F}_T}&= -\frac{1}{2}\int^T_0 |\alpha_s|^2 ds + \int^T_0 \alpha_s \cdot dX_s \nonumber \\ 
	&=-\frac{1}{2}\int^T_0 |\alpha_s|^2 ds + \int^T_0 \alpha_s \cdot (dW_s +\alpha_s ds)  \nonumber\\
	&= \frac{1}{2}\int^T_0 |\alpha_s|^2 ds + \int^T_0 \alpha_s dW_s \label{abs}
\end{align}
and the process defined by 
\begin{align}
	dW_t = -\alpha_t dt + dX_t 
\end{align}
is a $\bP-$Brownian motion. 
Then, under the finite entropy assumption, we have
\begin{align}
	\E^{\bP} \left[\ln \frac{d\bP}{d \bW}\right] =  \frac{1}{2}\E^{\bP}\left[\int^T_0 |\alpha_s|^2 ds \right].
\end{align}
\begin{Problem}
	Minimize the loss
	\begin{align}{\label{sb_loss}}
		\inf_{\alpha \in \mcal{A}} J(\alpha):=  \frac{1}{2}\E^{\bP}\left[\int^T_0 |\alpha_s|^2 ds \right]
	\end{align}
Under the constraint: $\mcal{L}({X_T})= \mu$, where 
\begin{align}
	dX_t = \alpha_t dt + dW_t , \ \ X_0 =0. 
\end{align}
In the setup above, $\lbrace W_t \rbrace$ is a Brownian motion under $\bP$, $\mcal{A}$ is collection of all adapted process such that 
\begin{align}
	\E^{\bP}\left[\int^T_0 |\alpha_s|^2 ds\right] < \infty. 
\end{align}
\end{Problem}

Henceforth, we set $T=1$. The following theorem gives the optimal drift for $0\le t<1$. 
\begin{theorem}\label{them_drift}
    The Schr{\"o}dinger Bridge problem is solved by the probability measure $\frac{d\bP}{d\bW}(W)=g(W_1)$ which is induced by the following SDE
\begin{align}
    d X_t = \alpha(t,X_t)dt + d W_t, \ \ X_0=0, \label{drift_sde}
\end{align}
where the drift $\alpha(t,x)$ takes the following form:
\begin{align}
    \alpha(t,x):=\frac{\E_{Z \sim \mu}[(Z-x) \exp(-\frac{1}{2(1-t)}|Z-x|^2+\frac{1}{2 } |Z|^2)]}{(1-t)\E_{Z \sim \mu}[\exp(-\frac{1}{2(1-t)}|Z-x|^2+\frac{1}{2 } |Z|^2)]}. \label{exact_drift}
\end{align}
and equivalently, $\alpha(t,x)=\frac{\nabla_x \E_{Z\sim \mu_G}[\frac{p}{\varphi}(x+ \sqrt{1-t} Z)]}{\E_{Z\sim \mu_G}[\frac{p}{\varphi}(x+ \sqrt{1-t} Z)]}$. 
\end{theorem}

Define $g=p/\varphi$. For $0<\epsilon<1$, define the relevant regularized quantities as
\begin{align}
    \mu^{\epsilon}=(1-\epsilon)\mu + \epsilon \mu_G, \quad g_\epsilon=\epsilon+(1-\epsilon)g, \quad H_\epsilon (t,x)=P_{1-t}g_\epsilon(x).
\end{align}
Then by definition, $H_\epsilon \geq \epsilon$, $H_\epsilon(0,0)=1$ and $H(0,0)=1$, and $H_\epsilon(1,x)=g_\epsilon(x). $ We now define the new `regularized' drift for the SDE:
\begin{align}
    b_\epsilon(t,x):=\frac{\nabla_x \E_{G\sim \mu_G}[g_\epsilon(x+ \sqrt{1-t} G)]}{\E_{G \sim \mu_G}[g_\epsilon(x+ \sqrt{1-t} G)]}= \nabla \log H_\epsilon(t,x)
\end{align}
Then at $t=1$, $b_\epsilon(1,x)=\nabla g_\epsilon(x)/g_\epsilon(x)$. 

The benefit of this regularization is that $b_\epsilon$ is now globally Lipschitz, as shown by the following lemma. 
\begin{lemma}[Lipschitz constant of $b_\epsilon$.]\label{lem:self}
Set
\begin{equation}\label{eq:constants}
A_\epsilon=(1-\epsilon)L,\qquad
B_\epsilon^2=\frac{A_\epsilon}{2\epsilon},\qquad
K_\epsilon=\frac{3A_\epsilon}{2\epsilon}.
\end{equation}
Then for  $0\le t \le 1$ and $x,y \in \bR^d$,
\begin{align}
|\nabla H_\epsilon(t,x)|^2 &\le2A_\epsilon[H_\epsilon(t,x)-\epsilon],\label{eq:self-bound}\\
|b_\epsilon(t,x)|&\le B_\epsilon,\qquad
|b_\epsilon(t,x)-b_\epsilon(t,y)|\le K_\epsilon|x-y|.\label{eq:sharp-drift}
\end{align}
And that
\begin{equation}\label{eq:fisher}
I_\epsilon:=\int\frac{|\nabla g_\epsilon(x)|^2}{g_\epsilon(x)}\,\mu_G(dx)
\le2A_\epsilon\le2L.
\end{equation}
\end{lemma}
\begin{proof}
    Define $F(x):=H_\epsilon(t,x)-\epsilon=(1-\epsilon)P_{1-t}g(x)$, then $F(x) \geq 0$. Also, since $\nabla g(x)$ is Lipschitz, then 
    \begin{align}
        |\nabla F(x)-\nabla F(y)| &\leq (1-\epsilon)\E[|\nabla g(x+\sqrt{1-t}G)-\nabla g(y+\sqrt{1-t}G)|] \\
        & \leq (1-\epsilon)L |x-y|. 
    \end{align}
As such, we have 
\begin{align}
    F(y) \leq F(x) + \nabla F(x) \cdot (y-x) + \frac{A_\epsilon}{2}|y-x|^2.
\end{align}
Since the inequality holds for any $x,y\in \bR^d$, we choose $y=x-A^{-1}_\epsilon \nabla F(x)$ to obtain: 
\begin{align}
    0 \leq F(x) -\frac{1}{2 A_\epsilon} |\nabla F(x)|^2
\end{align}
which gives \eqref{eq:self-bound}. Divide \eqref{eq:self-bound} by $H^2_\epsilon$, and recall that $H_\epsilon \geq \epsilon$, we obtain
\begin{align}
    \frac{|\nabla H_\epsilon(t,x)|^2}{H^2_\epsilon(t,x)} \leq \frac{2 A_\epsilon (H_\epsilon(t,x)- \epsilon)}{H^2_\epsilon(t,x)} \leq \frac{A_\epsilon}{2 \epsilon}.
\end{align}
Recall that $b_\epsilon(t,x)=\nabla \log H_\epsilon(t,x)$, we have
\begin{align}
    D b_\epsilon(t,x) = \frac{ D^2 H_\epsilon}{H_\epsilon} - \frac{\nabla H_\epsilon \otimes \nabla H_\epsilon}{H^2_\epsilon}
\end{align}
Then for $t<1$, $\|D^2H_\epsilon\|_{\mathrm{op}}\le A_\epsilon$ we have $\| D b_\epsilon(t,x)\|_{\mathrm{op}} \leq \frac{A_\epsilon}{\epsilon}+ \frac{A_\epsilon}{2 \epsilon}=\frac{3 A_\epsilon}{2 \epsilon}$. This shows \eqref{eq:sharp-drift}. The Lipschitz estimate extends to $t=1$ by continuity of $b_\epsilon$. Then, by setting $t=1$ in \eqref{eq:self-bound}, since $\nabla g$ is Lipschitz, we have: 
\begin{align}
    \frac{|\nabla g_\epsilon|^2}{g_\epsilon} \leq 2 A_\epsilon \frac{g_\epsilon - \epsilon}{g_\epsilon} \leq 2 A_\epsilon. 
\end{align}
Integrating this expression proves \eqref{eq:fisher}. 
\end{proof}
With Lemma \ref{lem:self}, we present the following theorem. 

\begin{theorem}\label{thm:bridge}
Under Assumption~\ref{ass:target}, the SDE
\begin{equation}\label{eq:population-sde}
dX_t^\epsilon=b_\epsilon(t,X_t^\epsilon)\,dt+dW_t, \qquad X_0^\epsilon=0,
\end{equation}
has a unique strong solution on $[0,1]$. Its path law $\bP_\epsilon$ satisfies
\begin{equation}\label{eq:tilt}
\frac{d\bP_\epsilon}{d\bW}(W)=g_\epsilon(W_1), \qquad \Law(X_1^\epsilon)=\mu^\epsilon.
\end{equation}
It is the unique minimizer of $\KL(\bP\|\bW)$ over path laws started at zero with terminal law $\mu^\epsilon$. For $0<t\le1$, its marginal density and a representation in distribution are
    \begin{equation}\label{eq:marginal}
    p_t^\epsilon(x)=\varphi_t(x)H_\epsilon(t,x),
    \qquad X_t^\epsilon\overset{\Law}=tZ+\sqrt{t(1-t)}\,G,
    \end{equation}
where $Z\sim\mu^\epsilon$ and $G\sim\mu_G$ are independent.
\end{theorem}
The claim that the SDE \eqref{eq:population-sde} has a strong solution follows from the fact that $b_\epsilon(t,x)$ is $K_\epsilon$--Lipchitz. The path-law identity for $\bP_\epsilon$ follows from Theorem \ref{them_drift}. The uniqueness of the minimizer claim is also classic, and we only show proof for the marginal representation below.
\begin{proof}(marginal density and representation)
Given a bounded continuous test function $\psi \in \mcal{C}(\bR^d)$, we have
\begin{align}
    \E_{\bP_\epsilon}[\psi(X_t)]&=\E_{\bW}[\E_\bW[g_\eps(W_1)|\mcal{F}_t] \psi(W_t)]\\
    &=\E_{\bW}[\psi(W_t)D_t], \qquad D_t:=\E_\bW[g_\epsilon(W_1)|\mcal{F}_t]\\
    &= \int \psi(x)\varphi_t(x)H_{\epsilon}(t,x)dx.
\end{align}
This shows that $p^\epsilon_t(x)=\varphi_t(x)H_\epsilon(t,x)$. 

Furthermore, let $F \in \mcal{C}(\Omega)$ be a bounded function. Then, 
\begin{align}
    \E_{\bP_\epsilon}[F(W)|W_1=Z] &= \frac{\E_{\bW}[F(W)g_\epsilon(W_1)|W_1=Z]}{\E_{\bW}[g_\epsilon(W_1)|W_1=Z]}\\
    &=\E_{\bW}[F(W)|W_1=Z].
\end{align}
This shows that $\bP_\eps(\cdot | W_1=Z)=\bW(\cdot | W_1=Z)$, which means that to obtain a path $X^\epsilon \sim \bP_\epsilon$, we will first sample a terminal $Z$ from the target $\mu^\epsilon$, condition on this $Z$, then sample a Brownian Bridge from $0$ to $Z$. Its marginal at each fixed time $t$ therefore satisfies
\begin{align}
   X^\epsilon_t\overset{\Law}=tZ+\sqrt{t(1-t)}G, \qquad Z\sim\mu^\epsilon,\quad G\sim\mu_G,\quad Z\perp G.
\end{align}
\end{proof}
The drift $b_\eps(t,x)$ is a martingale under $\bP_\eps$. The martingale property of the F\"ollmer drift is classical; see Lehec \cite[Lemma 11]{lehec2013entropy} and Eldan and Mikulincer \cite{eldanMikulincer2020}. We recall this property and the associated stochastic-integral representation for the regularized drift, as these identities play an important role in our subsequent analysis. We present a quick proof for completeness.

\begin{lemma}\label{lem:martingale}
Let $X^\eps_t$ be the solution of \eqref{eq:population-sde}, then  $\beta_t:=b_\epsilon(t,X_t^\epsilon)$ is a bounded, continuous martingale on $[0,1]$. That is, for $t<1$,
\begin{equation}\label{eq:beta-sde}
d\beta_t=Db_\epsilon(t,X_t^\epsilon)\,dW_t,
\end{equation}
and
\begin{equation}\label{eq:energy}
\E\int_0^1\|Db_\epsilon(t,X_t^\epsilon)\|_F^2\,dt =I_\epsilon-|b_\epsilon(0,0)|^2\le2A_\epsilon.
\end{equation}
For $0\le s\le t\le1$, let $F(t):=\E|\beta_t|^2$, then
\begin{equation}\label{eq:beta-increments}
\E|\beta_t-\beta_s|^2=F(t)-F(s).
\end{equation}
\end{lemma}

\begin{proof}
   By property of the Heat semi-group, we have
   \begin{align}
       \partial_t H_\eps(t,x)&=\partial_t P_{1-t} g_\eps(x) \\
       & = - \partial_s P_sg_\eps(x)|_{s=1-t} = -\frac{1}{2} \Delta P_{1-t} g_\eps(x) \\
       &= -\frac{1}{2} \Delta H_\eps(t,x).
   \end{align}
Define $v_\eps=\log H_\eps$, then we find 
\begin{align}
    \Delta v_\eps &= {\nabla\cdot\left(\frac{\nabla H_\eps}{H_\eps}\right)
    =\frac{\Delta H_\eps}{H_\eps}-\frac{|\nabla H_\eps|^2}{H_\eps^2}
    =\frac{\Delta H_\eps}{H_\eps}-|\nabla v_\eps|^2.} 
\end{align}
As such, the following holds
\begin{align}
    \partial_t v_\eps&= \frac{\partial_t H_\eps}{H_\eps} \\
    &=-\frac{1}{2} \frac{\Delta H_\epsilon}{H_\eps} = -\frac{1}{2} (\Delta v_\eps + |\nabla v_\eps|^2)
\end{align}
which gives
\begin{align}
    \partial_t v_\eps + \frac{1}{2}\Delta v_\eps + \frac{1}{2} |\nabla v_\eps|^2=0, \qquad v_\eps(1,x)= \log g_\eps(x)
\end{align}
 Since $b_\epsilon=\nabla_xv_\epsilon$, the matrix $Db_\epsilon=D_x^2v_\epsilon$ is symmetric for $t<1$. In particular, for each $i=1,\ldots,d$,
\begin{align*}
    \partial_{x_i}\!\left(\frac12|\nabla_xv_\epsilon|^2\right)
    &=\sum_{j=1}^d b_{\epsilon,j}\,\partial_{x_i}b_{\epsilon,j}
      =\sum_{j=1}^d b_{\epsilon,j}\,\partial_{x_j}b_{\epsilon,i}
      =\bigl((Db_\epsilon)b_\epsilon\bigr)_i.
\end{align*}
Thus $\nabla_x(\tfrac12|b_\epsilon|^2)=(Db_\epsilon)^\top b_\epsilon=(Db_\epsilon)b_\epsilon$.  Differentiating the equation for $v_\epsilon$ with respect to $x$ therefore yields
\begin{equation}\label{eq:b_eps_PDE}
    \partial_tb_\epsilon+\frac12\Delta_xb_\epsilon
      +(Db_\epsilon)b_\epsilon=0.
\end{equation}
Applying It\^o's formula component-wise to $\beta_t=b_\epsilon(t,X_t^\epsilon)$ gives
\begin{align*}
    d\beta_t
    &=\left[\partial_tb_\epsilon+\frac12\Delta_xb_\epsilon
       +(Db_\epsilon)b_\epsilon\right](t,X_t^\epsilon)\,dt
      +Db_\epsilon(t,X_t^\epsilon)\,dW_t\\
    &=Db_\epsilon(t,X_t^\epsilon)\,dW_t,
\end{align*}
where the drift vanishes by \eqref{eq:b_eps_PDE}. Here the $i$th component of the stochastic term is $\sum_{j=1}^d\partial_{x_j}b_{\epsilon,i}(t,X_t^\epsilon)\,dW_t^j$.

Meanwhile, Lemma~\ref{lem:self} gives $|\beta_t|\le B_\epsilon$ and $\|Db_\epsilon(t,x)\|_F^2\le dK_\epsilon^2$ for $t<1$. Hence $\beta$ is a bounded, continuous, square-integrable martingale on $[0,1)$. For $0\le s\le t<1$, we have
\begin{equation*}
    \beta_t-\beta_s=\int_s^t Db_\epsilon(r,X_r^\epsilon)\,dW_r.
\end{equation*}
Squaring the Euclidean norm and taking expectations, It\^o's isometry with conditioning gives
\begin{equation}\label{eq:mart_property}
    \E|\beta_t|^2-\E|\beta_s|^2
      =\E\int_s^t\|Db_\epsilon(r,X_r^\epsilon)\|_F^2\,dr=F(t)-F(s)
\end{equation}

It remains to justify the endpoint $t=1$. Assumption~\ref{ass:target}(A1) implies that $P_rg_\epsilon\to g_\epsilon$ and $\nabla_xP_rg_\epsilon=P_r\nabla g_\epsilon\to\nabla g_\epsilon$ uniformly as $r\downarrow0$, since both $g_\epsilon$ and $\nabla g_\epsilon$ are Lipschitz. Together with $H_\epsilon\ge\epsilon$ and continuity of $X^\epsilon$, this gives
\begin{equation*}
    \beta_t\longrightarrow\beta_1
      :=\frac{\nabla g_\epsilon(X_1^\epsilon)}{g_\epsilon(X_1^\epsilon)}
      \qquad\text{almost surely as }t\uparrow1.
\end{equation*}
The bound $|\beta_t|\le B_\epsilon$ also gives convergence in $L^2$. Passing to the limit in the conditional-expectation identity extends the martingale property to $[0,1]$, and the preceding increment identity then holds for $t=1$ as well.

Finally, Theorem~\ref{thm:bridge} gives $\Law(X_1^\epsilon)=g_\epsilon\mu_G$, so
\begin{align*}
    F(1)=\E|\beta_1|^2
    &=\int\left|\frac{\nabla g_\epsilon(x)}{g_\epsilon(x)}\right|^2
      g_\epsilon(x)\,\mu_G(dx)
      =\int\frac{|\nabla g_\epsilon(x)|^2}{g_\epsilon(x)}\,\mu_G(dx)
      =I_\epsilon.
\end{align*}
Taking $s=0$ in equation \eqref{eq:mart_property} and letting $t\uparrow1$, we have
\begin{equation*}
    \E\int_0^1\|Db_\epsilon(r,X_r^\epsilon)\|_F^2\,dr
      =F(1)-F(0)=I_\epsilon-|b_\epsilon(0,0)|^2
      \le2A_\epsilon,
\end{equation*}
where the last inequality follows from \eqref{eq:fisher}. This proves \eqref{eq:energy} and completes the proof.
\end{proof}

\subsection{Design of Numerical Algorithm}
In this section, we design numerical algorithm based on the regularized target measure. For $s=1-t$ we define 
\begin{align}\label{eq:exact_kernels}
    k_s(z,x)=s^{-d/2}\exp(-\frac{|z-x|^2}{2s} + \frac{|z|^2}{2}), \quad \nabla_x k_s(z,x)=\frac{z-x}{s}k_s(z,x).
\end{align}
So that the optimal drift in Theorem \ref{them_drift} can be written as 
\begin{align}
     \alpha(t,x):=\frac{\E_\mu[\nabla k_{1-t}(Z,x)]}{\E_\mu[k_{1-t}(Z,x)]}.
\end{align}
We also have the following identity:  
\begin{align}
    P_s g_\epsilon(x)&=\int \frac{d \mu^\epsilon}{d\mu_G}(x+\sqrt{s}y) d\mu_G(y) \\ 
    &=\int \left( \epsilon+(1-\epsilon)\frac{p(z)}{\varphi(z)} \right) \exp(-\frac{|z-x|^2}{2s}) \frac{1}{(2 \pi)^{\frac{d}{2}}} s^{-\frac{d}{2}} dz \\
    &= \epsilon + (1-\eps) \int \exp(-\frac{|z-x|^2}{2s} + \frac{|z|^2}{2})s^{-\frac{d}{2}} d\mu(z) \\ 
    &=\epsilon+(1-\eps) \E_\mu[k_s(Z,x)]
\end{align}
and taking $\epsilon=0$ gives $P_s g(x)=\E_\mu[k_s(Z,x)]$. As such, we have
\begin{align}
    b_\epsilon(t,x)= \frac{(1-\eps) \E_\mu[ \nabla k_{1-t}(Z,x)]}{\epsilon + (1-\eps) \E_\mu[ k_{1-t}(Z,x)] }.
\end{align}
Let $\mcal{D}=\lbrace Z_i \rbrace^M_{i=1}$ be iid with $Z_i \sim \mu$. We similarly define: 
\begin{align}
    \widehat H_{\epsilon, \mcal{D}}(t,x)= \epsilon + \frac{1-\epsilon}{M} \sum^M_{i=1} k_{1-t}(Z_i, x)
\end{align}
which is the Monte Carlo estimate of $\epsilon + (1-\eps) \E_\mu[ k_{1-t}(Z,x)]$. Hence, we have
\begin{align}
    \widehat b_{\eps, \mcal{D}}(t,x)=\frac{(1-\eps)M^{-1} \sum^M_{i=1} \nabla k_{1-t}(Z_i, x)}{\hat H_{\epsilon, \mcal{D}}(t,x)}. \label{eq:bhat}
\end{align}
With this definition, we consider the fully discretized \textit{empirical} Euler scheme and design: let $h=1/N$,
\begin{align}
    Y_{n+1} &=Y_n + h \widehat b_{\eps, \mcal{D}}(t_n,Y_n) + \Delta W_n, \qquad Y_0=0. 
\end{align}

\begin{algorithm}[ht]
\caption{Analytically regularized version of the original data generator}\label{alg:sampler}
\begin{algorithmic}[1]
\Require Fixed training data $\mcal{D}$, $0<\epsilon<1$, $N\ge1$, number of output particles $P\ge1$.
\State Set $h=1/N$ and $Y_0^{(j)}=0$ for $j=1,\ldots,P$.
\For{$n=0,\ldots,N-1$}
\State Set $t_n=nh$ and $s_n=1-t_n$.
\State Evaluate \eqref{eq:bhat} at each $Y_n^{(j)}$ using the same stored data.
\State Draw independent $\xi_n^{(j)}\sim N(0,I_d)$, independent of the training data.
\State Set $Y_{n+1}^{(j)}=Y_n^{(j)}+h\bh(t_n,Y_n^{(j)})+\sqrt h\,\xi_n^{(j)}$.
\EndFor
\State \Return $Y_N^{(1)},\ldots,Y_N^{(P)}$.
\end{algorithmic}
\end{algorithm}

To accommodate later analysis, we introduce the \textit{population} Euler scheme based on $b_\eps$: 
\begin{align}\label{eq:pop_euler_sde}
     U_{n+1} &=U_n + h  b_{\eps}(t_n,U_n) + \Delta W_n, \qquad U_0=0, 
\end{align}
where we comment that the law of $U_n$ is independent of the dataset $\mcal{D}$. We denote by 
\begin{align}
    \nu^{\eps,h}_{\mcal{D}}=\mcal{L}(Y_N|\mcal{D}), \qquad \rho^{\eps, h}=\mcal{L}(U_N).
\end{align}
We also write $\bP^E=\Law(U_0,\ldots,U_N)$ for the joint law of the population Euler chain and $\bQ_\D^E=\Law((Y_0,\ldots,Y_N)\mid\D)$ for the conditional joint law of the empirical Euler chain. The rest of the paper aims to bound the error of $\E_{\mcal{D}} W^2_2( \nu^{\eps,h}_{\mcal{D}}, \mu)$ where $\E_{\mcal{D}}$ denotes the expectation with respect to the data.


\section{Convergence analysis}\label{sec:convergence}
\subsection{Main theorem and rate of convergence}
In this section, we establish the convergence of the Algorithm \ref{alg:sampler} and provide error bound for $\E_{\mcal{D}} W^2_2( \nu^{\eps,h}_{\mcal{D}}, \mu)$. Throughout the proof, a generic constant $C$ is used which may vary line to line and it may depend on fixed constants $d,L,K_1$ but not on $\eps, h$ or $M$. In addition, we use $C_\eps$ to denote a constant that depend on $\eps$.

\begin{theorem}\label{thm:main}
Under the Assumption~\ref{ass:target}, let $N\ge1$ be an integer and $h=1/N$. let $\D$ contain $M\ge1$ i.i.d samples from $\mu$, which is independent of the generation noise $W$.

Then, for each fixed $0<\epsilon<1$, there is a finite $C_\epsilon$ such that
\begin{equation}\label{eq:main-fixed}
\E_\D W_2^2(\ve,\mu^\epsilon)
\le C_\epsilon\left\{h^2+
\frac{1+\log(M+1)}{\sqrt{M h^{d/2}}}\right\}.
\end{equation}
Furthermore, there exists a constant $C$, independent of $0<\epsilon<1$, $h$, and $M$, such that
\begin{equation}\label{eq:main-joint}
\E_\D W_2^2(\ve,\mu)
\le C\left\{\epsilon+[1+\log(M+1)]\sqrt{h+\frac{1}{M\epsilon^2h^{d/2}}}\right\}.
\end{equation}
\end{theorem}
\begin{remark}
Note that the statements in the theorem is about the conditional probability law, not a finite empirical cloud of generated particles. Also, the full-interval convergence here refers to the terminal Euler value $Y_N$ at $t=1$ while the last drift evaluation is at $1-h$. In our analysis, the empirical drift is not asserted to remain regular as $t\uparrow1$ for fixed $M$.

Time refinement alone with a fixed dataset size does not in general guarantee consistency. And corollary 3.2 only provides sufficient joint parameter scalings for convergence. Also, the dataset $\mcal{D}$ is fixed throughout the entire process in Algorithm \ref{alg:sampler} which shall not be changed for anytime in between. This practical convention is one of the sources of difficulty in the proof. 
\end{remark}

\begin{corollary}[Convergence rates]\label{cor:rates}
Under the assumptions of Theorem~\ref{thm:main}, let $\ell_M=1+\log(M+1)$.

\begin{enumerate}[label=(\roman*)]
\item For fixed $\epsilon\in(0,1)$, choosing
    \begin{equation}
        h_M\asymp M^{-2/(d+8)}\ell_M^{4/(d+8)}
    \end{equation}
gives
    \begin{equation}\label{eq:fixed-rate}
        \E_\D W_2^2(\nu_\D^{\epsilon,h_M},\mu^\epsilon) \le C_\epsilon M^{-4/(d+8)}\ell_M^{8/(d+8)}.
    \end{equation}

\item For fixed $\epsilon\in(0,1)$, a sufficient condition for first-order convergence in the root-mean-square Wasserstein distance is
    \begin{equation}\label{eq:first_h_requirement}
        M(h)\asymp h^{-(d+8)/2}[\log(1/h)]^2.
    \end{equation}
Under this choice,
    \begin{equation}
    \left[\E_\D W_2^2(\nu_\D^{\epsilon,h},\mu^\epsilon)\right]^{1/2}\le C_\epsilon h.
    \end{equation}

\item For joint convergence to the original target $\mu$, for $M$ sufficiently large, choosing
    \begin{equation}\label{eq:joint-parameters}
    h_M\asymp M^{-2/(d+4)}\ell_M^{-4/(d+4)},\qquad \epsilon_M=\left(\frac{\ell_M^{d+2}}{M}\right)^{1/(d+4)}
    \end{equation}
gives
    \begin{equation}\label{eq:final_rate}
    \E_\D W_2^2(\nu_\D^{\epsilon_M,h_M},\mu) \le C\left(\frac{\ell_M^{d+2}}{M}\right)^{1/(d+4)}.
    \end{equation}
\end{enumerate}
\end{corollary}

\begin{proof}
For part (i), by \eqref{eq:main-fixed}, we balance the two error terms by setting
\begin{equation}
h^2=\frac{\ell_M}{\sqrt M\,h^{d/4}},
\qquad\text{which gives}\qquad
h=M^{-2/(d+8)}\ell_M^{4/(d+8)}.
\end{equation}
Substituting this choice into \eqref{eq:main-fixed} yields
\begin{equation}
\E_\D W_2^2(\nu_\D^{\epsilon,h_M},\mu^\epsilon)
\le C_\epsilon M^{-4/(d+8)}\ell_M^{8/(d+8)}.
\end{equation}

For part (ii), to achieve first-order convergence, it suffices that the second error term in \eqref{eq:main-fixed} satisfies
\begin{equation}
    \frac{\ell_M}{\sqrt{Mh^{d/2}}}=O(h^2), \qquad\text{or equivalently}\qquad Mh^{(d+8)/2}\gtrsim\ell_M^2.
\end{equation}
Choosing $M(h)\asymp h^{-(d+8)/2}[\log(1/h)]^2$ gives $\ell_{M(h)}=O(\log(1/h))$ and $\sqrt{M(h)h^{d/2}}\asymp h^{-2}\log(1/h)$. Hence the error is $O(h^2)$, and \eqref{eq:main-fixed} gives the desired first-order estimate.

For part (iii), by \eqref{eq:main-joint}, we first balance the two terms in the approximation error (square root term):
\begin{equation}
    h=\frac{1}{M\epsilon^2h^{d/2}}, \qquad\text{which gives}\qquad
    h=(M\epsilon^2)^{-2/(d+2)}.
\end{equation}
We then balance the regularization and approximation errors by setting $\epsilon=\ell_M\sqrt h$. Combining these two identities yields
\begin{equation}
h_M=M^{-2/(d+4)}\ell_M^{-4/(d+4)},\qquad
\epsilon_M=\left(\frac{\ell_M^{d+2}}{M}\right)^{1/(d+4)}.
\end{equation}
In particular, these choices satisfy
\begin{equation}
\frac{1}{M\epsilon_M^2h_M^{d/2}}=h_M,
\qquad
\ell_M\sqrt{h_M}=\epsilon_M.
\end{equation}
Therefore, by \eqref{eq:main-joint},
\begin{align}
\E_\D W_2^2(\nu_\D^{\epsilon_M,h_M},\mu)
&\le C\left[\epsilon_M+\ell_M\sqrt{2h_M}\right]\notag\\
&\le C\epsilon_M
=C\left(\frac{\ell_M^{d+2}}{M}\right)^{1/(d+4)}.
\end{align}
\end{proof}

\subsection{A priori estimates}
In this section, we provide a priori estimates related to our schemes. Lemma \ref{thm:time} gives a first order error estimate for the discrete population Euler scheme using the martingale representation in Lemma \ref{lem:martingale}.

\begin{lemma}[First-order population Euler error]\label{thm:time}
Let $X_t^\epsilon$ solve \eqref{eq:population-sde}, and let $U_n$ follow the Euler scheme \eqref{eq:pop_euler_sde}, driven by the same Brownian motion. Then
\begin{align}
\max_{0\le n\le N}\E|X_{t_n}^\epsilon-U_n|^2
&\le2A_\epsilon e^{2K_\epsilon}h^2,\label{eq:time-point}\\
\E\max_{0\le n\le N}|X_{t_n}^\epsilon-U_n|^2
&\le8A_\epsilon e^{2K_\epsilon}h^2.\label{eq:time-max}
\end{align}
Consequently $W_2(\re,\mu^\epsilon)\le\sqrt{2A_\epsilon}e^{K_\epsilon}h$.
\end{lemma}
\begin{proof}
Take the difference between the following two equations:
\begin{align*}
    X^\eps_{t_{n+1}}&=X^\eps_{t_n}+\int_{t_n}^{t_{n+1}}b_\eps(s,X^\eps_s)\,ds+\Delta W_n,\\
    U_{n+1}&=U_n+\int_{t_n}^{t_{n+1}}b_\eps(t_n,U_n)\,ds+\Delta W_n.
\end{align*}
We obtain
\begin{equation}
    e_{n+1}=e_n+r_n+h\delta_n,\qquad e_0=0,
\end{equation}
where $e_n:=X_{t_n}^\epsilon-U_n$ and
\begin{equation}
    r_n:=\int_{t_n}^{t_{n+1}}\bigl[b_\eps(s,X^\eps_s)-b_\eps(t_n,X^\eps_{t_n})\bigr]\,ds,
    \qquad \delta_n:=b_\eps(t_n,X^\eps_{t_n})-b_\eps(t_n,U_n).
\end{equation}
Summing up this recursive relation gives
\begin{equation}
    e_n=R_n+h\sum_{k=0}^{n-1}\delta_k,\qquad R_n:=\sum_{k=0}^{n-1}r_k.
\end{equation}
Due to the martingale property of $b_\eps(s,X^\eps_s)$ and its stochastic-integral representation in Lemma~\ref{lem:martingale}, we have, by stochastic Fubini's theorem,
\begin{align*}
 r_k&=\int_{t_k}^{t_{k+1}}\int_{t_k}^s Db_\eps(r,X_r^\eps)\,dW_r\,ds\\
 &=\int_{t_k}^{t_{k+1}}(t_{k+1}-r)Db_\eps(r,X_r^\eps)\,dW_r.
\end{align*}
The interchange of integrals is justified by the square-integrability estimate \eqref{eq:energy}. Consequently,
\begin{equation}
 R_n=\int_0^{t_n}w_h(r)Db_\eps(r,X_r^\eps)\,dW_r,\qquad
 w_h(r)=t_{k+1}-r\quad\text{for }r\in[t_k,t_{k+1}),
\end{equation}
where $0\le w_h(r)\le h$. By It\^o's isometry and \eqref{eq:energy},
\begin{align}
 \E|R_n|^2
 &=\E\int_0^{t_n}w_h(r)^2\|Db_\eps(r,X_r^\eps)\|_F^2\,dr\notag\\
 &\le h^2\E\int_0^1\|Db_\eps(r,X_r^\eps)\|_F^2\,dr
 \le 2A_\epsilon h^2.\label{eq:time-residual}
\end{align}
Moreover, by Minkowski's inequality and the spatial Lipschitz continuity of $b_\eps$, we have
\begin{align*}
 \|e_n\|_{L_2}
 &\le \|R_n\|_{L_2}+h\sum_{k=0}^{n-1}\|\delta_k\|_{L_2}\\
 &\le \sqrt{2A_\eps}\,h+K_\eps h\sum_{k=0}^{n-1}\|e_k\|_{L_2}.
\end{align*}
The discrete Gronwall inequality therefore gives
\begin{equation*}
 \|e_n\|_{L_2}\le\sqrt{2A_\eps}\,h(1+K_\eps h)^n
 \le\sqrt{2A_\eps}\,e^{K_\eps}h,
\end{equation*}
which proves \eqref{eq:time-point}.

For the second part of the inequality, denote by $R^*=\max_{0\le n\le N}|R_n|$. From the same error decomposition, we obtain pathwise
\begin{equation*}
 |e_n|\le R^*+K_\eps h\sum_{k=0}^{n-1}|e_k|.
\end{equation*}
Applying the discrete Gronwall inequality again gives $|e_n|\le R^*e^{K_\eps}$. Since $(R_n)_{n=0}^N$ is a square-integrable martingale, Doob's $L^2$ maximal inequality and \eqref{eq:time-residual} yield
\begin{align*}
 \E\max_{0\le n\le N}|e_n|^2
 &\le e^{2K_\eps}\E|R^*|^2
 \le4e^{2K_\eps}\E|R_N|^2
 \le8A_\eps e^{2K_\eps}h^2.
\end{align*}
This proves \eqref{eq:time-max}. Finally, since $\Law(X_1^\eps)=\mu^\eps$ and $\Law(U_N)=\re$, the joint construction $(X_1^\eps,U_N)$ provides an admissible coupling. Hence
\begin{equation*}
 W_2^2(\re,\mu^\eps)\le\E|X_1^\eps-U_N|^2
 \le2A_\eps e^{2K_\eps}h^2,
\end{equation*}
which completes the proof.
\end{proof}

In what follows, We denote by $m_p = \E_{\mu}[|Z|^p]$ i.e. the $p-$th moment of the target distribution. To obtain estimates uniform in $\epsilon$, we use the marginal representation\eqref{eq:marginal} rather than the Lipschitz bound for $b_\epsilon$.

\begin{lemma}[Exact-process moments]\label{lem:weighted}
Let $S_0=1+\sqrt{m_2+d}$. Then given any $0<\epsilon<1$ and $0\le t\le1$, the following relations hold:
\begin{align}
\E(1+|X_t^\epsilon|)&\le S_0,\label{eq:first-moment}\\
\E[(1+|X_t^\epsilon|)|b_\epsilon(t,X_t^\epsilon)|^2]
&\le2L(1+\sqrt d),\label{eq:weighted-fisher}\\
\int|z|^4\mu^\epsilon(dz)&\le m_4+d(d+2).\label{eq:reg-fourth}
\end{align}
\end{lemma}
\begin{proof}
    For relation \eqref{eq:first-moment}, recall \eqref{eq:marginal}, we have for $Z \sim \eps \mu_G +(1-\eps)\mu$:
    \begin{align}
        \E[|X^\eps_t|^2] & \leq t^2 \E[|Z|^2]+t(1-t)\E[|G|^2] \\ 
        &\leq t^2 (m_2 +d) +t(1-t)d \\ 
        & \leq m_2 +d 
    \end{align}
which gives \eqref{eq:first-moment}. 
For \eqref{eq:weighted-fisher}, recall that $|b_\eps|^2 =|\nabla H_\eps|^2/H^2_\eps$; Then by Theorem \ref{thm:bridge}, and \eqref{eq:self-bound} we have: 
\begin{align}
    \E[(1+|X^\eps_t|) |b_\eps(t,X_t^\eps)|^2] & = \int \varphi_t(x) (1+|x|) \frac{|\nabla H_\eps|^2}{H_\eps} dx \\
    &\le2A_\epsilon\int\varphi_t(x)(1+|x|)\,dx\\
&\le2L(1+\sqrt{td})\le2L(1+\sqrt d).
\end{align}
And at $t=0$, \eqref{eq:weighted-fisher} follows directly from \eqref{eq:self-bound} and $H_\epsilon(0,0)=1$. Lastly, the mixture definition gives the exact identity
\begin{align}
    \int|z|^4\mu^\epsilon(dz)=(1-\epsilon)m_4+\epsilon\E|G|^4,
\end{align}
and $\E|G|^4=d(d+2)$. This completes the proof. 
\end{proof}

The following inequality provides a-priori estimates over the kernels as defined in \eqref{eq:exact_kernels}. 
\begin{lemma}\label{lem:kernel}
For any $0<s\le1$ and $x\in\bR^d$, it holds that 
\begin{align}
\E_\mu [k_s(Z,x)^2] &\le c_0s^{-d/2}(1+|x|),\label{eq:k-second}\\
\E_\mu[|\nabla_xk_s(Z,x)|^2] &\le c_1s^{-d/2-1}(1+|x|).\label{eq:gradk-second}
\end{align}
where the finite constants $c_0, c_1$ are defined as
\begin{equation}\label{eq:kernel-constants}
c_0=K_1\int_{\bR^d}(1+|y|)e^{-|y|^2}\,dy,\qquad
c_1=K_1\int_{\bR^d}|y|^2(1+|y|)e^{-|y|^2}\,dy.
\end{equation}
\end{lemma}
\begin{proof}
Recall the definition of $k_s(z,x)$, and set $q(x)=p(x)e^{|x|^2}$ we have: 
\begin{align}
    \E_\mu [k_s(Z,x)^2]&=s^{-d} \int \exp \left( -\frac{|z-x|^2}{s} \right) q(z) dz \\ 
    &= s^{-d/2} \int \exp \left( -|y|^2 \right) q(x+\sqrt{s}y) dy \\ 
    &\leq s^{-d/2} K_1 \int \exp \left( -|y|^2 \right) (1+|x|)(1+|y|)  dy =c_0s^{-d/2}(1+|x|). 
\end{align}
In the second equality above, we used Assumption 1 (A2). 
Similarly, we have 
\begin{align}
    \E_\mu[|\nabla_xk_s(Z,x)|^2] &= s^{-d} \int \frac{|z-x|^2}{s^2} \exp \left( -\frac{|z-x|^2}{s} \right) q(z) dz \\ 
    &=s^{-d/2-1} \int |y|^2 \exp(-|y|^2) q(x+\sqrt{s}y) dy \\
    & \leq s^{-d/2-1} K_1 \int |y|^2 \exp(-|y|^2) (1+|x|)(1+|y|) dy=c_1s^{-d/2-1}(1+|x|),
\end{align}
which completes the proof. 
\end{proof}
Next, we show the stability and provide some moment estimates for $\lbrace Y_n \rbrace_{n=0,...,N}$. 

\begin{lemma}\label{lem:moments}
Let $R_\D=\max_{1\le i\le M}|Z_i|$. Then for every dataset and every Brownian path,
\begin{equation}\label{eq:path-stability}
|Y_n|\le R_\D+2\max_{j\le n}|W_{t_j}|,\qquad 0\le n\le N.
\end{equation}
Consequently,
\begin{align}
m_4(\ve)&\le8R_\D^4+128(4/3)^4d(d+2),\label{eq:emp-fourth}\\
m_4(\re)&\le8B_\epsilon^4+8d(d+2),\label{eq:pop-fourth}\\
\E_\D R_\D^4&\le[2\log(MA_\mu)+4]^2.\label{eq:max-data}
\end{align}
Here $m_4(Q):=\int|x|^4Q(dx)$ where $Q \in \mcal{P}(\bR^d)$ is a probability measure. In particular, the averaged empirical fourth moment is $O([1+\log(M+1)]^2)$ uniformly in $\epsilon$ and $h$.
\end{lemma}
\begin{proof}
    First of all, denote 
 \begin{align}
    m(t,x)= \frac{\sum^M_{i=1} Z_i k_{1-t}(Z_i, x)}{\sum^M_{i=1} k_{1-t}(Z_i, x)}, \quad  \eta(t,x)=\frac{(1-\epsilon)M^{-1}\sum_i k_{1-t}(Z_i,x)}{\epsilon+(1-\epsilon)M^{-1}\sum_i k_{1-t}(Z_i,x)}
 \end{align}   
note that: 
    \begin{align}
        \widehat b_{\eps, \mcal{D}}(t,x) &= \frac{(1-\eps)/M \sum^M_{i=1} \frac{Z_i-x}{1-t} k_{1-t}(z,x)}{\eps + (1-\eps)/M \sum^M_{i=1} k_{1-t}(z,x)} \\ 
        &= \frac{1}{1-t} \Big( \frac{ \frac{1-\eps}{M} \sum^M_{i=1} Z_i k_{1-t}(Z_i,x) }{\eps + \frac{1-\eps}{M} \sum^M_{i=1} k_s(Z_i,x) } -x \eta(t,x) \Big) = \frac{1}{1-t} \eta(t,x) (m(t,x)-x). 
    \end{align}
As such, we rewrite the discretized SDE for $Y_n$ as
\begin{align}
    Y_{n+1}&=Y_n+h \eta(t_n, Y_n) \frac{m(t_n,Y_n)-Y_n}{1-t_n} + \Delta W_n, \qquad Y_0=0.\\ 
    &=(1-\lambda_n)Y_n + \lambda_n m(t_n, Y_n) + \Delta W_n, \qquad \lambda_n=\frac{h \eta(t_n,Y_n)}{1-t_n}. \label{eq:Yn_recursive}
\end{align}
By using this recursive relation, write $m_j=m(t_j,Y_j)$, we have
\begin{align}
    Y_n = \sum^{n-1}_{j=0} P_j \lambda_j m_j + \sum^{n-1}_{j=0} P_j (W_{t_{j+1}}-W_{t_j}), \qquad P_j=\Pi^{n-1}_{l=j+1} (1-\lambda_l).
\end{align}
Furthermore, by definition of $P_j$, we have 
\begin{align}
    P_j\lambda_j &= P_j(\lambda_j-1)+P_j=-P_{j-1} +P_j\\
    &\Rightarrow P_j \lambda_j= P_j-P_{j-1}. 
\end{align}
As such, since $\lambda_n \leq 1$, we have 
\begin{align}
    \sum_{j=0}^{n-1}P_j\lambda_j =1-\prod_{\ell=0}^{n-1}(1-\lambda_\ell)\le1.
\end{align}
In the meantime, we have 
\begin{align}
     |\sum^{n-1}_{j=0} P_j (W_{t_{j+1}}-W_{t_j})| &= |W_{t_n} - \sum_{j=1}^{n-1}(P_j-P_{j-1})W_{t_j}| \\
     & \leq 2\max_{j\le n}|W_{t_j}|
\end{align}
where in the second inequality we used that $0 \leq P_{j-1} \leq P_j \leq 1 $. As such for \eqref{eq:Yn_recursive}, we have:
\begin{align}
    |Y_n| \leq R_\mcal{D}+2 \max_{j \leq n} |W_{t_j}|,
\end{align}
and this proves \eqref{eq:path-stability}. 
Next, by Doob's inequality with $p=4$, we have that
\begin{align}
    \E[|Y_n|^4|\mcal{D}] &\leq 8 R^4_{\mcal{D}} + 16 \times 8 \E[\max |W_{t_j}|^4 | \mcal{D}] \\ 
    & \leq 8 R^4_{\mcal{D}}+ 128 (\frac{4}{3})^4 \E[|W_1|^4] \\ 
    &= 8 R^4_{\mcal{D}}+128(4/3)^4d(d+2),
\end{align}
and it proves \eqref{eq:emp-fourth}. 
Next, regarding the discretized population Euler scheme, we have
\begin{align}
    U_N=h\sum_n b_\epsilon(t_n,U_n)+W_1 
\end{align}
which gives $|U_N| \leq B_{\eps}+|W_1|$. As such, we have
\begin{align}
    \E[|U_N|^4] & \leq 8 B^4_\eps + 8 \E[|W_1|^4]= 8B_\epsilon^4+8d(d+2),\label{eq:pop-fourth_proof}
\end{align}
yielding \eqref{eq:pop-fourth}.
Lastly, define $A_\mu=\E[ \exp(|Z_i|^2/2)]$ which is finite by Assumption~\ref{ass:target}(A2),  we then have the Markov inequality
\begin{align}
    \mathbb{P}(R_\D^2>r) & \leq \sum^M_{i=1} \mathbb{P}(|Z_i|^2 \geq r) \\
    &\leq M \E[ \exp(|Z_i|^2/2 - \frac{r}{2}) \mathbf{1}_{|Z_i|^2 \geq r} ] \le MA_\mu e^{-r/2}.
\end{align}
Hence, we have $\mathbb{P}(R_\D^2>r) \leq \min\{1,MA_\mu e^{-r/2}\}$. 
Then, define $r_0=2 \log (MA_\mu)$, by using the \textit{distribution-function identity}\footnote{$\E[X^p]=p\int^\infty_0 t^{p-1} \mathbb{P}(X>t) dt$.}
\begin{align}
    \E_\mcal{D}[R^4_{\mcal{D}}]&= \int^\infty_0 2 r \mathbb{P}(R^2_{\mcal{D}}>r)dr \\
    &\leq \int^{r_0}_0 2r \mathbb{P}(R^2_{\mcal{D}}>r) dr + M A_\mu \int^\infty_{r_0} 2r e^{-\frac{r}{2}} dr\\
    &\leq r^2_0+MA_\mu(4r_0+8)e^{-\frac{r_0}{2}}.
\end{align}
By choice of $r_0$, $MA_\mu e^{-\frac{r_0}{2}}=1$, this shows that 
\begin{align}
    \E_\mcal{D}[R^4_{\mcal{D}}] \leq r^2_0 +4 r_0 +8 \leq \left( 2 \log(M A_\mu)+4\right)^2 \sim \mcal{O}([1+\log(M+1)]^2),
\end{align}
and it concludes the proof. 
\end{proof}

\begin{lemma}\label{lem:ratio}
At a deterministic point $(t,x)$ with $s=1-t>0$,
\begin{equation}\label{eq:ratio-error}
\E_\D|\bh(t,x)-\be(t,x)|^2
\le\frac{2(1-\epsilon)^2}{M\epsilon^2}(1+|x|) \left[c_1s^{-d/2-1}+c_0|\be(t,x)|^2s^{-d/2}\right].
\end{equation}
Furthermore, with $S_d=1+2/d$,
\begin{equation}\label{eq:grid-sum}
h\sum_{n=0}^{N-1}(1-t_n)^{-d/2-1}\le S_dh^{-d/2}.
\end{equation}
\end{lemma}
\begin{remark}
   This pointwise estimate may be integrated over a random state independent of $\D$. However, such estimate is not true in general when a data dependent random variable $X_\mcal{D}$ is plugged in for $x$. 
\end{remark}
\begin{proof}
At a deterministic point $(t,x)$, write $s=1-t$ and define the $\bR^d$-valued random variable
\begin{equation*}
 \xi(Z):=\nabla_x k_s(Z,x)-b_\eps(t,x)k_s(Z,x).
\end{equation*} Then, by the definition of $b_\eps(t,x)$, we have
\begin{align}
     & b_\epsilon(t,x)= \frac{(1-\eps) \E_\mu[ \nabla k_{1-t}(Z,x)]}{\epsilon + (1-\eps) \E_\mu[ k_{1-t}(Z,x)] } \\
     &\Rightarrow \frac{\eps}{1-\eps} b_\eps = \E_\mu[\nabla k_{1-t}(Z,x) -b_\eps(t,x)k_{1-t}(Z,x)].
\end{align}
Recalling the definition of $\widehat b_{\eps, \D}$ in \eqref{eq:bhat}: 
    \begin{align}
      \widehat b_{\eps, \D}(t,x)-b_{\eps}(t,x)&=\frac{1-\eps}{\widehat H_{\eps,\D} (t,x)}\left[ \frac{1}{M} \sum^M_{i=1} (\nabla k_s(Z_i,x) -b_\eps(t,x)k_s(Z_i,x)) - \frac{\eps}{1-\eps}b_\eps(t,x) \right]\label{eq:mean_var_est} \\ 
      & =\frac{1-\eps}{\widehat H_{\eps,\D}(t,x)} \frac{1}{M}\sum^M_{i=1}(\xi(Z_i)-\E_\mu\xi(Z)).
    \end{align}
 This gives:
 \begin{align}
     \E_\D[|\widehat b_{\eps, \D}(t,x)-b_{\eps}(t,x)|^2] &\leq \frac{(1-\eps)^2}{M\eps^2}
\E_\mu|\xi(Z)-\E_\mu\xi(Z)|^2\notag\\
&\le\frac{(1-\eps)^2}{M\eps^2}\E_\mu|\xi(Z)|^2.\label{eq:bhat_ineq}
 \end{align}
Moreover, by Lemma~\ref{lem:kernel},
\begin{align}
\E_\mu|\xi(Z)|^2 &\le2\E_\mu|\nabla_xk_s(Z,x)|^2 +2|b_\eps(t,x)|^2\E_\mu k_s(Z,x)^2\notag\\
&\le2(1+|x|)\left[ c_1s^{-d/2-1}+c_0|b_\eps(t,x)|^2s^{-d/2} \right].
\end{align}
Combining these estimates proves \eqref{eq:ratio-error}.

For the second assertion, note that
$1-t_n=(N-n)h$, so
\begin{align}
    h\sum_{n=0}^{N-1}(1-t_n)^{-d/2-1} &=h^{-d/2}\sum_{j=1}^Nj^{-1-d/2} \\
&\le h^{-d/2}\left(1+\int_1^\infty r^{-1-d/2}\,dr\right) \\
&=(1+\frac{2}{d})h^{-\frac{d}{2}},
\end{align}
which completes the proof. 
\end{proof}

\subsection{Law comparisons} In this section, we show a few results that compare the path laws of the different stochastic processes. We begin with the classical maximal coupling construction, which yields the weighted total variation bound for Wasserstein distances; see Villani \cite[Theorem 6.15]{villani2009optimal}. We then combine this bound with a fourth-moment estimate and the relationship between Hellinger distance and relative entropy. 

\begin{lemma}\label{lem:transport}
Let probability measures $P,Q$ be defined on $\bR^d$ with finite fourth moments, then it holds that
\begin{equation}\label{eq:transport}
W_2^2(P,Q) \le 2\sqrt{2[m_4(P)+m_4(Q)]}\,\sqrt{\KL(P\|Q)}.
\end{equation}
Furthermore, if $P$ is deterministic and $Q_\D$ is data dependent so it is random, then
\begin{equation}\label{eq:transport-random}
\E_\D W_2^2(P,Q_\D) \le2\sqrt{2[m_4(P)+\E_\D m_4(Q_\D)]} \sqrt{\E_\D\KL(P\|Q_\D)}.
\end{equation}
\end{lemma}
\begin{proof}
    To show the two inequalities, we create coupling between the two measures $P$ and $Q$. Let $\lambda:=P+Q$ which is not necessarily a probability measure, and define $l(x)= \frac{dP}{d \lambda}, q(x)= \frac{dQ}{d \lambda}$. We define $c(x)=\min \lbrace  l(x), q(x) \rbrace$. Then we have
    \begin{align}
        l(x)&=c(x)+(l(x)-q(x))_+ \\ 
        q(x)&=c(x)+(q(x)-l(x))_+
    \end{align}
Define $r:=\int (l(x)-q(x))_+ d\lambda = \int (q(x)-l(x))_+ d\lambda$. We then define:
\begin{align}
    \pi_{\text{res}}(dx,dy)= \frac{(l(x)-q(x))_+ (q(y)-l(y))_+ }{r} \lambda(dx) \lambda(dy)
\end{align}
for $r>0$. When $r = 0$, then $P=Q$ so the claim of the lemma is immediate. 

We then further define the following coupling: 
\begin{align}
    \pi(dx, dy)= c(x) \lambda(dx) \delta_x(dy) +  \pi_{\text{res}}(dx,dy).
\end{align}
One readily checks that this is a probability measure that has marginals $P$ and $Q$. Under such construction, we have 
\begin{align}
    W^2_2(P,Q) &\leq \int |x-y|^2 \pi(dx, dy) \\
    &=0 + \int |x-y|^2 \pi_{\text{res}}(dx, dy) \\
    & \leq 2 \int |x|^2 (l(x)-q(x))_+ \lambda(dx) + 2 \int |x|^2 (q(x)-l(x))_+ \lambda(dx) \\
    & \leq 2 \int |x|^2 \big | (\sqrt{l(x)}-\sqrt{q(x)})(\sqrt{l(x)}+\sqrt{q(x)}) \big | \lambda(dx)\\ 
    & \leq 2\big(\int (\sqrt{l(x)}-\sqrt{q(x)})^2 \lambda(dx)\big)^{\frac{1}{2}} \big( \int |x|^4 (\sqrt{l(x)} +\sqrt{q(x)})^2 \lambda(dx) \big)^{\frac{1}{2}}
\end{align}
In the inequality above, we used the Hellinger-entropy inequality $\int (\sqrt{l(x)}-\sqrt{q(x)})^2 \lambda(dx)= H^2(P,Q) \leq \KL(P\|Q)$. And also 
$ \int |x|^4 (\sqrt{l(x)} +\sqrt{q(x)})^2 \lambda(dx) \leq 2 \int |x|^4 (l(x)+q(x)) \lambda(dx)$. This proves \eqref{eq:transport}. Meanwhile, equation \eqref{eq:transport-random} holds by taking expectation $\E_\mcal{D}$ over \eqref{eq:transport} and use Cauchy-Schwarz inequality. 
\end{proof}

For the next part, we derive an expression between the joint law of the discretized population Euler process  $\bP^E$ and the conditional joint law of the empirical Euler process $\bQ_{\D}^E$. We also denote by $p^E$ and $q_\D^E$ the joint densities of $(U_1,\ldots,U_N)$ under $\bP^E$ and $(Y_1,\ldots,Y_N)$ under $\bQ_\D^E$, respectively.

We use $\bP_\eps$ to denote the path law of the exact process $\lbrace X^\eps_t \rbrace_{0\leq t \leq 1}$. Define the following continuous process via interpolation: 
\begin{align}
    d\bar Y_{t}=\widehat b_{\eps, \mcal{D}}(t_n,\bar Y_{t_n}) dt + dW_t, \qquad t \in [t_n, t_{n+1}), \bar Y_0=0. 
\end{align}
whose conditional law we denote by $\bQ_{\mcal{D}}$. We have the following lemma: 

\begin{lemma}\label{lem:entropy}
 Given the laws $\bP^E$ and $\bP_\epsilon$ independent of a fixed dataset $\D$, the following relations hold:
\begin{equation}\label{eq:entropy-discrete}
\KL(\bP^E\|\bQ_\D^E) =\frac h2\sum_{n=0}^{N-1} \E_{\bP^E}|b_\epsilon(t_n,U_n)-\bh(t_n,U_n)|^2,
\end{equation} and
\begin{equation}\label{eq:entropy-continuous}
\KL(\bP_\epsilon\|\bQ_\D) =\frac12\sum_{n=0}^{N-1}\int_{t_n}^{t_{n+1}}\E_{\bP_\epsilon}|b_\epsilon(t,X_t)-\bh(t_n,X_{t_n})|^2\,dt.
\end{equation}
\end{lemma}
\begin{proof}
For the first claim, note that since both Euler schemes are Markov chains with the same deterministic initial condition $U_0=Y_0=0$, we have
\begin{align}
    p^E(x_1,\ldots,x_N)&=\prod_{i=0}^{N-1}p_i^E(x_{i+1}\mid x_i),\\
    q_\D^E(x_1,\ldots,x_N)&=\prod_{i=0}^{N-1}q_{i,\D}^E(x_{i+1}\mid x_i),
\end{align}
where $x_0=0$, and the transition densities are given by
\begin{align}
    p_i^E(y\mid x)&=\varphi_h\bigl(y-x-hb_\eps(t_i,x)\bigr),\\
    q_{i,\D}^E(y\mid x)&=\varphi_h\bigl(y-x-h\widehat b_{\eps,\D}(t_i,x)\bigr).
\end{align}
Here $\varphi_h$ denotes the density of $\mathcal N(0,hI_d)$. Equivalently, the corresponding transition probability distributions are
\begin{align}
\bP_i^E(\cdot\mid x)&=\mathcal N(x+hb_\eps(t_i,x),hI_d),\\
\bQ_{i,\D}^E(\cdot\mid x)&=\mathcal N(x+h\widehat b_{\eps,\D}(t_i,x),hI_d).
\end{align}
Recall that for two Gaussian distributions with the same covariance matrix $hI_d$,
\begin{equation}
\KL\bigl(\mathcal N(m_1,hI_d)\|\mathcal N(m_2,hI_d)\bigr)
=\frac{|m_1-m_2|^2}{2h},\qquad m_1,m_2\in\bR^d.
\end{equation}
Consequently,
\begin{equation}
\KL\bigl(\bP_n^E(\cdot\mid x)\|\bQ_{n,\D}^E(\cdot\mid x)\bigr)
=\frac h2\left|b_\eps(t_n,x)-\widehat b_{\eps,\D}(t_n,x)\right|^2.
\end{equation}

By the chain rule for relative entropy and the tower property of conditional expectation, we then have
\begin{align}
    \KL(\bP^E\|\bQ_\D^E) &=\sum_{n=0}^{N-1}\E_{\bP^E}\left[ \E_{\bP^E}\left[ \left.\log\frac{p_n^E(U_{n+1}\mid U_n)} {q_{n,\D}^E(U_{n+1}\mid U_n)}\right|U_n \right]\right]\notag\\
    &=\sum_{n=0}^{N-1}\E_{\bP^E}\left[ \KL\bigl(\bP_n^E(\cdot\mid U_n)\| \bQ_{n,\D}^E(\cdot\mid U_n)\bigr)\right]\notag\\
    &=\frac h2\sum_{n=0}^{N-1}\E_{\bP^E} \left|b_\eps(t_n,U_n)-\widehat b_{\eps,\D}(t_n,U_n)\right|^2.
\end{align}
This proves \eqref{eq:entropy-discrete}.

For a fixed dataset $\D$, the continuous process $\bar Y_t$ induces a probability measure $\bQ_\D$ whose Radon--Nikodym derivative with respect to the Wiener measure $\bW$ is given by
\begin{align}
    Z_\D:=\frac{d\bQ_\D}{d\bW}(X)
    &=\exp\left(\int_0^1\widehat b_{\eps,\D}(t_n,X_{t_n})\cdot dW_t
    -\frac12\int_0^1|\widehat b_{\eps,\D}(t_n,X_{t_n})|^2\,dt\right)\notag\\
    &=\prod_{n=0}^{N-1}\exp\left(\widehat b_{\eps,\D}(t_n,X_{t_n})\cdot\Delta W_n
    -\frac h2|\widehat b_{\eps,\D}(t_n,X_{t_n})|^2\right),
    \label{eq:empirical-RN}
\end{align}
where $n$ in the first integral is determined by $t\in[t_n,t_{n+1})$, and $W_t$ denotes the Brownian motion under $\bW$. For fixed $\D$, $\eps>0$ and $N$, the empirical drift is bounded and so the stochastic exponential is a true martingale. Hence Girsanov's theorem gives the stated density.

Furthermore, the exact population path law $\bP_\eps$ satisfies
\begin{equation}
    \frac{d\bP_\eps}{d\bW}(X) =\exp\left(\int_0^1 b_\eps(t,X_t)\cdot dW_t -\frac12\int_0^1|b_\eps(t,X_t)|^2\,dt\right).
\end{equation}
The population drift $b_\eps$ is bounded for fixed $\eps>0$, so the above change of measure is also justified by Girsanov's theorem.

We now compute the relative entropy. Taking the logarithm of the likelihood ratio, we obtain
\begin{align}
    \KL(\bP_\eps\|\bQ_\D)
    &=\E_{\bP_\eps}\left[\log\frac{d\bP_\eps}{d\bQ_\D}(X^\eps)\right]\notag\\
    &=\E_{\bP_\eps}\left[\log\left(\frac{d\bP_\eps}{d\bW}\frac{d\bW}{d\bQ_\D}\right)(X^\eps)\right]\\
    &=\E_{\bP_\eps}\left[\int_0^1\left(b_\eps(t,X_t^\eps)-\widehat b_{\eps,\D}(t_n,X_{t_n}^\eps)\right)\cdot dX_t^\eps
    -\frac12\int_0^1\left(|b_\eps(t,X_t^\eps)|^2-|\widehat b_{\eps,\D}(t_n,X_{t_n}^\eps)|^2\right)dt\right]\notag\\
    &=\E_{\bP_\eps}\left[\int_0^1\left(b_\eps(t,X_t^\eps)-\widehat b_{\eps,\D}(t_n,X_{t_n}^\eps)\right)\cdot\left(dW_t^\eps+b_\eps(t,X_t^\eps)\,dt\right)\right.\notag\\
    &\hspace{30mm}\left.-\frac12\int_0^1\left(|b_\eps(t,X_t^\eps)|^2-|\widehat b_{\eps,\D}(t_n,X_{t_n}^\eps)|^2\right)dt\right]\notag\\
    &=\frac12\sum_{n=0}^{N-1}\int_{t_n}^{t_{n+1}}
    \E_{\bP_\eps}\left|b_\eps(t,X_t^\eps)-\widehat b_{\eps,\D}(t_n,X_{t_n}^\eps)\right|^2\,dt,
\end{align}
where $W_t^\eps$ is Brownian motion under $\bP_\eps$, and we used $dX_t^\eps=b_\eps(t,X_t^\eps)\,dt+dW_t^\eps$.
This proves \eqref{eq:entropy-continuous} and completes the proof.
\end{proof}

Lastly, we conclude this section by proving a regularization bias. 
\begin{proposition}\label{prop:mixture}
The regularization satisfies
\begin{equation}\label{eq:mixture-upper}
W_2^2(\mu^\epsilon,\mu) \le \epsilon(m_2+d).
\end{equation}
\end{proposition}
\begin{proof}
Let $Z\sim\mu$, $G\sim\mu_G$, and a Bernoulli variable $B$ with $\mathbb P(B=1)=\epsilon$ be independent. Set $Z^\epsilon=(1-B)Z+BG$. Then $\Law(Z^\epsilon)=\mu^\epsilon$ and we have 
\begin{align}
    \E|Z^\epsilon-Z|^2&= \E[ \E[|B(Z-G)|^2 \big|B]]\\
    & = \epsilon \E|G-Z|^2=\epsilon(d+m_2),
\end{align}
due to $\E G=0$. Since $W_2^2(\mu^\epsilon,\mu)\leq \E|Z^\epsilon-Z|^2$, this coupling proves \eqref{eq:mixture-upper}.
\end{proof}

\subsection{Proof of the main theorem}
\begin{proof}(Theorem \ref{thm:main}). 
\textit{Part I: Fixed regularization.}
First, note that
\begin{equation}
    U_n=h\sum_{k=0}^{n-1}b_\eps(t_k,U_k)+W_{t_n},
\end{equation}
and hence, by the boundedness of $b_\eps$ and $\E|W_{t_n}|\le\sqrt d$,
\begin{equation}
    \E_{\bP^E}[1+|U_n|]\le 1+B_\eps+\sqrt d.
\end{equation}
Since $U_n$ is independent of $\D$, by \eqref{eq:entropy-discrete} and the empirical drift estimate, we have
\begin{align}
    \E_\D\big[\KL(\bP^E\|\bQ_\D^E)\big] &=\frac h2\sum_{n=0}^{N-1}\E_{\bP^E}\E_\D |b_\eps(t_n,U_n)-\bh(t_n,U_n)|^2 \\
    & \le \frac{(1-\eps)^2}{M\eps^2}h\sum_{n=0}^{N-1}\E_{\bP^E} \left[(1+|U_n|)\left(c_1(1-t_n)^{-d/2-1} +c_0|b_\eps(t_n,U_n)|^2(1-t_n)^{-d/2}\right)\right] \\
    &\le \frac{(1-\eps)^2(c_1+c_0B_\eps^2)(1+B_\eps+\sqrt d)}{M\eps^2} h\sum_{n=0}^{N-1}(1-t_n)^{-d/2-1}\notag\\
    &\le \frac{V_\eps}{Mh^{d/2}},\label{eq:fixed-entropy}
\end{align}
where we used $h\sum_{n=0}^{N-1}(1-t_n)^{-d/2-1}\le (1+2/d)h^{-d/2}$, and
\begin{equation}
    V_\eps=\frac{(1-\eps)^2(c_1+c_0B_\eps^2)(1+B_\eps+\sqrt d)}{\eps^2} \left(1+\frac2d\right).
\end{equation}
In particular, $V_\eps$ is independent of $M$ and $h$. By the data-processing inequality,
\begin{equation}\label{eq:kl_processing}
    \E_\D\big[\KL(\re\|\ve)\big] \le \E_\D\big[\KL(\bP^E\|\bQ_\D^E)\big] \le \frac{V_\eps}{Mh^{d/2}}.
\end{equation}

Meanwhile, by \eqref{eq:transport-random} and Lemma~\ref{lem:moments}, we obtain
\begin{align}
    \E_\D W_2^2(\re,\ve)
    &\le 2\sqrt{2\left(m_4(\re)+\E_\D[m_4(\ve)]\right)} \sqrt{\E_\D\KL(\re\|\ve)}\notag\\
    &\le C_d[1+B_\eps^2+\log(MA_\mu)] \sqrt{\frac{V_\eps}{Mh^{d/2}}}.
\end{align}
Here the second inequality follows from the fourth-moment estimates and \eqref{eq:kl_processing}. The triangle inequality then gives
\begin{align}
    \E_\D W_2^2(\ve,\mu^\epsilon) &\le 2\E_\D W_2^2(\ve,\re)+2W_2^2(\re,\mu^\epsilon)\notag\\
    &\le C_d[1+B_\eps^2+\log(MA_\mu)] \sqrt{\frac{V_\eps}{Mh^{d/2}}} +4A_\eps e^{2K_\eps}h^2.\label{eq:fixed-explicit}
\end{align}

Finally, since $\eps>0$ is fixed and $A_\mu\ge1$, we have
\begin{equation}
    1+B_\eps^2+\log(MA_\mu) \le (1+B_\eps^2+\log A_\mu)[1+\log(M+1)].
\end{equation}
Therefore, absorbing the constants independent of $M$ and $h$ into $C_\eps$, \eqref{eq:fixed-explicit} yields
\begin{equation}
    \E_\D W_2^2(\ve,\mu^\epsilon) \le C_\eps\left\{h^2+\frac{1+\log(M+1)}{\sqrt{Mh^{d/2}}}\right\},
\end{equation}
which proves \eqref{eq:main-fixed}.

\textit{Part II: Joint convergence.}
We now establish \eqref{eq:main-joint}. First, we estimate $\E_\D\KL(\bP_\eps\|\bQ_\D)$ using \eqref{eq:entropy-continuous}. By the martingale property of $\beta_t=b_\eps(t,X_t^\eps)$ and It\^o's isometry, we have
\begin{align}
    &\sum_{n=0}^{N-1}\int_{t_n}^{t_{n+1}}\E_{\bP_\eps} |b_\eps(t,X_t^\eps)-b_\eps(t_n,X_{t_n}^\eps)|^2\,dt=\sum_{n=0}^{N-1}\int_{t_n}^{t_{n+1}} \E_{\bP_\eps}\int_{t_n}^t\|Db_\eps(s,X_s^\eps)\|_F^2\,ds\,dt\notag\\
    &\le h\,\E_{\bP_\eps}\int_0^1\|Db_\eps(s,X_s^\eps)\|_F^2\,ds \le 2A_\eps h\le 2Lh.\label{eq:time-entropy}
\end{align}
Here the last inequality follows from \eqref{eq:energy}.

Furthermore, since $X^\eps$ is independent of $\D$, by Lemmas~\ref{lem:ratio} and \ref{lem:weighted}, with $s_n=1-t_n$, we obtain
\begin{align}
    &\E_{\bP_\eps}\E_\D |\widehat b_{\eps,\D}(t_n,X_{t_n}^\eps)-b_\eps(t_n,X_{t_n}^\eps)|^2 \\
    &\le\frac{2(1-\eps)^2}{M\eps^2} \Big[c_1s_n^{-d/2-1}\E_{\bP_\eps}(1+|X_{t_n}^\eps|)
+c_0 s_n^{-d/2}\E_{\bP_\eps}\big[(1+|X_{t_n}^\eps|)|b_\eps(t_n,X_{t_n}^\eps)|^2\big]\Big] \\
    &\le\frac{2}{M\eps^2}\Big[c_1S_0s_n^{-d/2-1}+2Lc_0(1+\sqrt d)s_n^{-d/2}\Big].
\end{align}
Since $s_n\le1$, summing over $n$ and using
$h\sum_{n=0}^{N-1}(1-t_n)^{-d/2-1}\le (1+2/d)h^{-d/2}$ gives
\begin{equation}\label{eq:sampling-entropy}
    h\sum_{n=0}^{N-1}\E_{\bP_\eps}\E_\D |b_\eps(t_n,X_{t_n}^\eps)-\bh(t_n,X_{t_n}^\eps)|^2 \le\frac{V_0}{M\eps^2h^{d/2}},
\end{equation}
where $V_0=2(1+2/d)[c_1S_0+2Lc_0(1+\sqrt d)]$ is independent of $\eps$, $h$, and $M$.

Combining \eqref{eq:entropy-continuous}, \eqref{eq:time-entropy}, and \eqref{eq:sampling-entropy}, and using $|a+b|^2\le2|a|^2+2|b|^2$, we obtain
\begin{align}
    \E_\D\KL(\bP_\eps\|\bQ_\D) &\le\sum_{n=0}^{N-1}\int_{t_n}^{t_{n+1}}
    \E_{\bP_\eps}|b_\eps(t,X_t^\eps)-b_\eps(t_n,X_{t_n}^\eps)|^2\,dt\notag\\
    &\quad+h\sum_{n=0}^{N-1}\E_{\bP_\eps}\E_\D |b_\eps(t_n,X_{t_n}^\eps)-\bh(t_n,X_{t_n}^\eps)|^2 \\
    &\le2Lh+\frac{V_0}{M\eps^2h^{d/2}}.\label{eq:joint-entropy}
\end{align}
By the data-processing inequality,
\begin{equation}
    \E_\D\KL(\mu^\eps\|\ve) \le\E_\D\KL(\bP_\eps\|\bQ_\D).
\end{equation}
Consequently, applying \eqref{eq:transport-random}, together with Lemmas~\ref{lem:weighted} and \ref{lem:moments}, yields
\begin{align}
    \E_\D W_2^2(\ve,\mu^\eps)
    &\le2\sqrt{2\left(m_4(\mu^\eps)+\E_\D[m_4(\ve)]\right)} \sqrt{\E_\D\KL(\mu^\eps\|\ve)}\notag\\
    &\le C[1+\log(M+1)] \sqrt{2Lh+\frac{V_0}{M\eps^2h^{d/2}}}\notag\\
    &\le C[1+\log(M+1)] \sqrt{h+\frac{1}{M\eps^2h^{d/2}}},\label{eq:joint-transport}
\end{align}
where $C$ is independent of $\eps$, $h$, and $M$. Here we used the uniform fourth-moment bounds $m_4(\mu^\eps)\le m_4+d(d+2)$ and $\E_\D[m_4(\ve)]\le C_d[1+\log(MA_\mu)]^2$.

Finally, by the triangle inequality and the regularization estimate $W_2^2(\mu^\eps,\mu)\le\eps(m_2+d)$, we have
\begin{align}
    \E_\D W_2^2(\ve,\mu)&\le2\E_\D W_2^2(\ve,\mu^\eps)+2W_2^2(\mu^\eps,\mu)\notag\\
    &\le2C[1+\log(M+1)]\sqrt{h+\frac{1}{M\eps^2h^{d/2}}} +2\eps(m_2+d)\notag\\
    &\le C\left\{\eps+[1+\log(M+1)] \sqrt{h+\frac{1}{M\eps^2h^{d/2}}}\right\}.
\end{align}
This proves \eqref{eq:main-joint} and completes the proof.
\end{proof}



\section{Numerical convergence studies}\label{sec:numerics}

\subsection{Objectives, implementation, and targets}
In this section, we present numerical examples to study the convergence behavior of Algorithm~\ref{alg:sampler} in one and two dimensions. First, we fix the regularization parameter and investigate convergence toward $\mu^\eps$, examining the $\mcal{O}(1/N)$ rate when $M$ grows according to \eqref{eq:first_h_requirement}. Second, we study convergence toward the original target $\mu$ and compare the observed decay with \eqref{eq:final_rate} when $\eps$ and $h$ are scaled jointly. The experiments will use finite particle ensembles to approximate the conditional laws appearing in the theoretical bounds. 

\subsection{1-D Examples.}
To study the convergence rate, we consider two one-dimensional examples: a Gaussian distribution and a bimodal Gaussian mixture. The target distributions used in the experiments are
\begin{align}
    \mu_{\mathrm G}=\mathcal N(0.35,0.4^2), \qquad \mu_{\mathrm{BM}}=0.5\,\mathcal N(-0.85,0.32^2)+0.5\,\mathcal N(0.85,0.32^2).
\end{align}

With a single fixed training set $\mathcal D=(Z_1,\dots,Z_M)$, we simulate each trajectory $k=1,\dots,K$ according to
\begin{align}
Y^{(k)}_{n+1}=Y^{(k)}_n+h\widehat b_{\epsilon,\D}(t_n,Y^{(k)}_n)+\Delta W^{(k)}_n,\qquad Y^{(k)}_0=0,\quad h=1/N.
\end{align}
We denote the training sample size by $M$, which is used to estimate the drift, and the number of Euler particles by $K$, which is used to approximate the terminal conditional law. For each $N$ and $M$, we form the empirical distribution and measure its root mean squared Wasserstein error:
\begin{align}
\widehat\nu^{\eps}_{\D,h,K}=K^{-1}\sum_{k=1}^K\delta_{Y_N^{(k)}},\qquad
\left(\mathbb E_{\D,W}\,W_2^2(\widehat\nu^{\eps}_{\D,h,K},\mu^\epsilon)\right)^{1/2}.
\end{align}
Here the expectation includes both the training data and the generated particles. The empirical measure $\widehat\nu^\eps_{\D,h,K}$ differs from the conditional law $\nu^{\eps,h}_\D$ because of finite-particle sampling. This discrepancy tends to zero as $K$ increases. We study this effect below by varying $K$ and independently estimating the sampling error of exact target particles, referred to as the Monte Carlo (MC) floor. We note that this reference level is not a universal lower bound on the Euler-particle error. 

For the one-dimensional Wasserstein distance, the quantile formula gives, for any $\mu,\nu\in\mcal P_2(\bR)$,
\begin{align}
    W^2_2(\mu,\nu)=\int^1_0 |F^{-1}_\mu(a)-F^{-1}_\nu(a)|^2\,da. \label{eq:W2_1d}
\end{align}
In particular, given two ordered particle sets $\{Y^i\}_{i=1}^K$ and $\{Z^i\}_{i=1}^K$ with
\begin{align}
    Y^1\le Y^2\le\cdots\le Y^K,\qquad Z^1\le Z^2\le\cdots\le Z^K,
\end{align}
and empirical measures $\widehat\mu_K=K^{-1}\sum_{i=1}^K\delta_{Y^i}$ and $\widehat\nu_K=K^{-1}\sum_{i=1}^K\delta_{Z^i}$, equation~\eqref{eq:W2_1d} becomes
\begin{align}
W_2^2(\widehat\mu_K,\widehat\nu_K)=\frac1K\sum_{i=1}^K|Y^i-Z^i|^2.
\end{align}

In our experiments, we reduce the sampling error by comparing the ordered Euler particles directly with the continuous target $\mu^\eps$, rather than with a second empirical sample. Specifically, we use
\begin{align}
    W^2_2\left(\frac1K\sum_{i=1}^K\delta_{Y^i},\mu^\eps\right)
    &=\sum_{i=1}^K\int_{(i-1)/K}^{i/K}|Y^i-F^{-1}_{\mu^\eps}(u)|^2\,du\\
    &=\frac1K\sum_{i=1}^K(Y^i)^2-2\sum_{i=1}^KY^ia_i+m_2(\mu^\eps),
\end{align}
where $a_i=\int_{(i-1)/K}^{i/K}F^{-1}_{\mu^\eps}(u)\,du$ and $m_2(\mu^\eps)=\int x^2\mu^\eps(dx)$.

To test first-order convergence with fixed $\eps=0.15$, we vary $M$ according to
\begin{align}
    M(N)=\left\lceil64(N/8)^p[\log(N+1)/\log9]^2\right\rceil. \label{eq:reduced_h_requirement}
\end{align}
The choice $p=4.5$ follows the theoretical scaling in \eqref{eq:first_h_requirement}. Since this requires a large training sample, we also study the less demanding choice $p=2.5$. We take $N\in\{8,12,16,24,32,48,64\}$.

\begin{figure}[htbp]
\centering
\makebox[\textwidth][c]{%
    \includegraphics[width=1.1\textwidth]{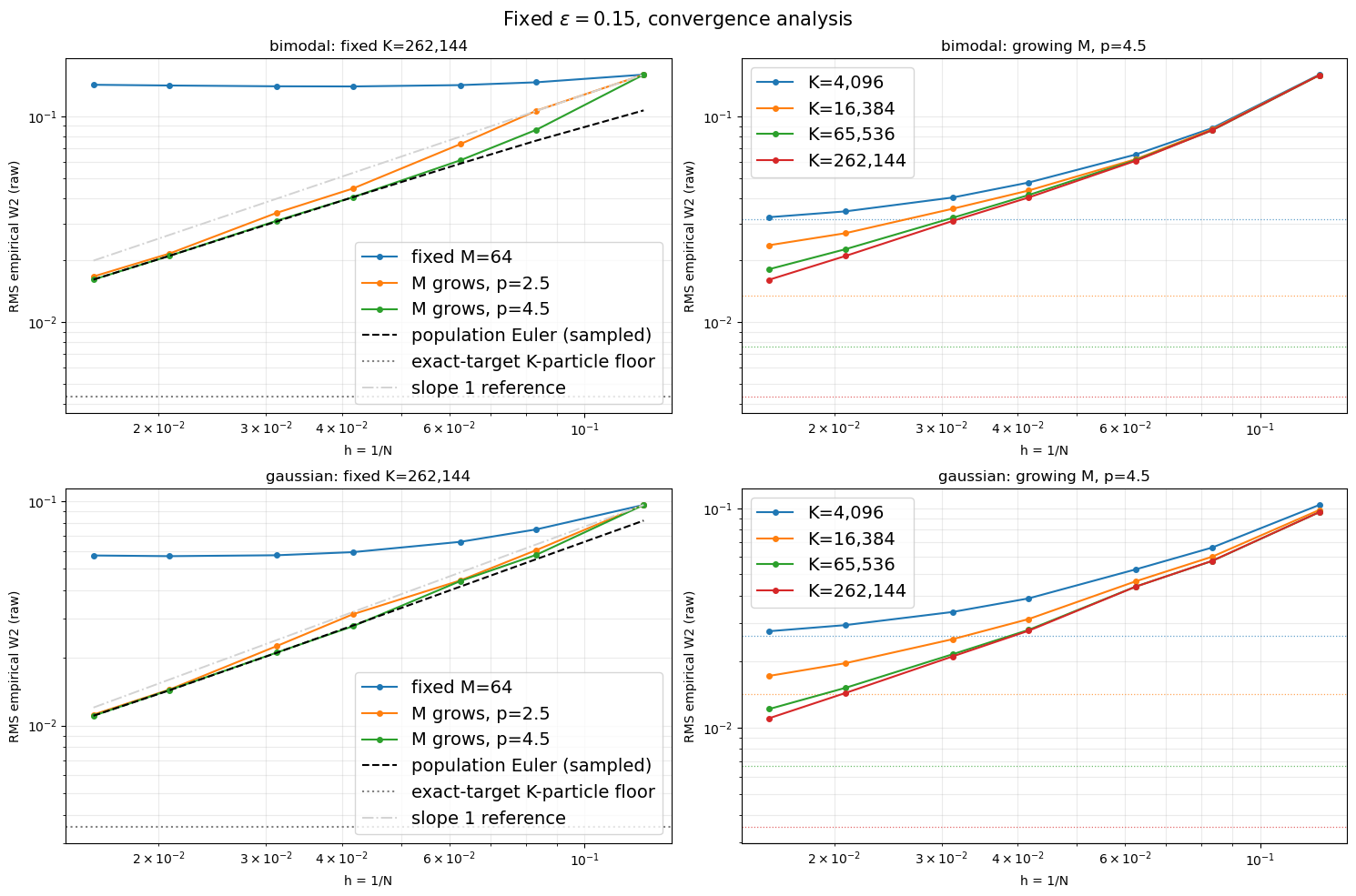}
}
\caption{Fixed-regularization convergence in one dimension, with $\epsilon=0.15$. Top: bimodal target; bottom: Gaussian target. Left: RMS empirical $W_2$ error to the continuous target $\mu^\epsilon$ at $K=2^{18}$, comparing fixed $M=64$, growing schedules $p=2.5,4.5$, and sampled population Euler. Right: varying $K$ under $p=4.5$. Squared errors are averaged over 12 independent runs before taking the square root. Dotted lines show target-sampling baselines; dash-dotted lines indicate first-order decay.}\label{fig:bimodal_1d}
\end{figure}

The results are presented in Figure~\ref{fig:bimodal_1d}, with the bimodal target in the top row and the Gaussian target in the bottom row. The two left panels use $K=2^{18}$ and compare the fixed training size $M=64$ with the growing schedules in \eqref{eq:reduced_h_requirement}. The blue curve corresponds to fixed $M$, and the orange and green curves correspond to $p=2.5$ and $p=4.5$, respectively. The black dashed curve in the left panels is the sampled population-Euler baseline, and the light gray dash-dotted line indicates first-order decay. The two right panels show the effect of varying the generated sample size $K$ under the $p=4.5$ schedule. Results are averaged over 12 independent runs.

It is observed from the left two panels that for both target distributions, the convergence rate is roughly $\mcal{O}(1/N)$: when $p=4.5$ the first order decay trend is clear tested over finer grids (larger $N$). The first order convergence rate persists even when a smaller scaling of $M$ is chosen by taking $p=2.5$. Importantly, in both cases the Monte Carlo (MC) floor were not subtracted which prevents spuriously large convergence rate. The MC floor is shown in gray horizontal dashed lines for both figures. For the two panels on the right, we observe that the MC floor gets smaller when the generated sample size gets large. These observations suggest that the sufficient training-size requirement can be conservative for the examples considered here. 

To study joint convergence, we specialize \eqref{eq:final_rate} to $d=1$ and compare the numerical results with the theoretical rate
\begin{align}
   \E_\D W_2^2(\nu_\D^{\epsilon_M,h_M},\mu)\le C\left(\frac{\ell_M^3}{M}\right)^{1/5},
   \qquad \ell_M=\log(M+1),
\end{align}
with $h_M\asymp M^{-2/5}\ell_M^{-4/5}$ and $\epsilon_M\asymp\ell_M^{3/5}M^{-1/5}$. The executed schedule is
\begin{align}
    \epsilon_M=0.30( \ell_M^3/M)^{1/5},\qquad
N_M=\max\{2,\operatorname{round}( \ell_M^2/(22\epsilon_M^2))\},
\end{align}
with $M=2^6,2^7,\ldots,2^{15}$ and $h_M=1/N_M$.
\begin{figure}[htbp]
\centering
\makebox[\textwidth][c]{%
    \includegraphics[width=1.1\textwidth]{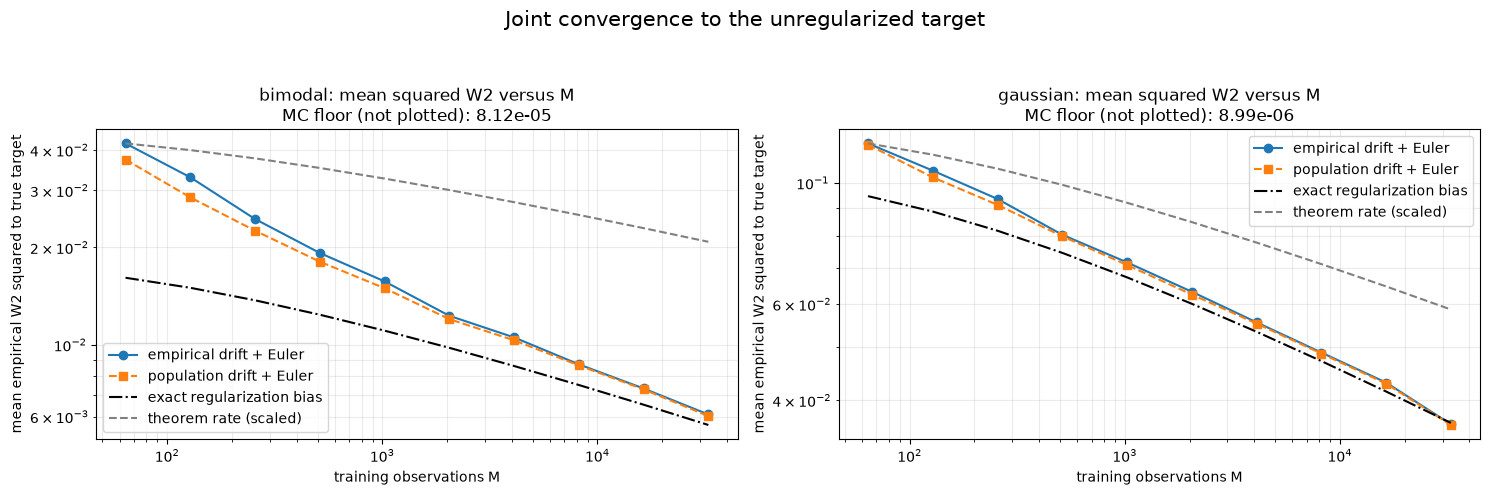}
}
\caption{Joint convergence toward the original one-dimensional target $\mu$. Left: bimodal target; right: Gaussian target. Mean squared empirical $W_2$ errors at $K=2^{16}$, averaged over 10 independent runs, compare empirical and population Euler drifts with the numerically integrated regularization bias $W_2^2(\mu^{\epsilon_M},\mu)$. The gray dashed reference is proportional to $(\log^3(M+1)/M)^{1/5}$, scaled to the first empirical-Euler value.}\label{fig:bimodal_1d_joint}
\end{figure}

For this example, we fix $K=2^{16}$ and average the squared errors over 10 independent runs. In Figure~\ref{fig:bimodal_1d_joint}, the left panel corresponds to the bimodal target and the right panel to the Gaussian target. The blue curve shows the mean squared error $W_2^2(\widehat\nu_{\D,h_M,K}^{\epsilon_M},\mu)$ for the Euler scheme with drift estimated from $M$ training observations. The orange curve shows the corresponding mean squared error for the regularized population Euler scheme \eqref{eq:pop_euler_sde}, using the population drift instead of the empirical estimator. The black dash-dotted curve is the regularization bias $W_2^2(\mu^{\epsilon_M},\mu)$, computed by quantile integration without trajectory simulations. The gray dashed curve is a vertically scaled reference proportional to $(\ell_M^3/M)^{1/5}$.

The observed decay is faster than its theoretical reference over the tested range. This is consistent with the convergence analysis, which provides an upper bound, and supports convergence as $M$ increases with $\epsilon_M$ and $h_M$ scaled appropriately. The results also suggest that the bound may not be sharp for these targets. Future work will therefore focus on refining the analysis to better capture the observed decay. 

\subsection{2-D Example}
As a second set of examples, we repeat the experiments in Section 4.2 using two-dimensional target distributions. The first is a bimodal Gaussian mixture,
\begin{align}
\mu_1=0.45\,\mathcal N_2(m_1,\Sigma_1)+0.55\,\mathcal N_2(m_2,\Sigma_2),
\end{align}
where
\begin{gather*}
m_1=\begin{pmatrix}-1.25\\-0.55\end{pmatrix},\qquad
m_2=\begin{pmatrix}1.25\\0.75\end{pmatrix},\\
\Sigma_1=\begin{pmatrix}0.30&0.06\\0.06&0.22\end{pmatrix},\qquad
\Sigma_2=\begin{pmatrix}0.22&-0.04\\-0.04&0.30\end{pmatrix}.
\end{gather*}
The second is a four-mode Gaussian mixture,
\[
\mu_2=\sum_{j=1}^4w_j\mathcal N_2(m_j,\Sigma_j),\qquad(w_1,w_2,w_3,w_4)=(0.2,0.3,0.3,0.2),
\]
with covariance matrices
\begin{gather*}
\Sigma_1=\begin{pmatrix}0.25&0.06\\0.06&0.28\end{pmatrix},\qquad
\Sigma_2=\begin{pmatrix}0.28&-0.08\\-0.08&0.28\end{pmatrix},\\
\Sigma_3=\begin{pmatrix}0.26&0.07\\0.07&0.30\end{pmatrix},\qquad
\Sigma_4=\begin{pmatrix}0.28&-0.04\\-0.04&0.23\end{pmatrix},
\end{gather*}
and mean vectors $m_1=(-1.25,-1.10)^\top$, $m_2=(-1.25,1.10)^\top$, $m_3=(1.25,-1.10)^\top$, and $m_4=(1.25,1.10)^\top$.

For the two-dimensional examples, the quantile-based formula \eqref{eq:W2_1d} is no longer available. We therefore use two metrics to assess convergence.
\begin{itemize}
    \item First, we consider the sliced Wasserstein distance
\begin{equation}
\mathrm{SW}_2^2(\mu,\nu)
= \int_{\mathbb S^{d-1}} W_2^2\bigl((P_\theta)_\#\mu,(P_\theta)_\#\nu\bigr)
\,d\sigma(\theta),
\end{equation}
where $P_\theta(x)=\langle\theta,x\rangle$ and $\sigma$ is the uniform probability measure on $\mathbb S^1$. The integral is approximated using finitely many projection directions, with each one-dimensional $W_2$ computed via quantiles.
\item Second, we approximate the full two-dimensional transport costs using two empirical measures with $K$ particles each:
\begin{equation}
W_2^2(\widehat\mu_K,\widehat\nu_K) = \frac1K\min_{\pi\in S_K} \sum_{i=1}^K \|X_i-Y_{\pi(i)}\|^2.
\end{equation}
For large $K$, we use spatial matching to reduce computational cost. Let $C_{K,r}$ denote the returned assignment cost, $K^{-1}\sum_i\|X_i-Y_{\pi(i)}\|^2$, in run $r$. It equals the exact empirical $W_2^2$ for optimal assignment and is an upper estimate when spatial matching is used. The spatial matching is used in case where $K$ is large, say $K=2^15$. So to reduce computational cost, and memory burden, we recursively partition the particle sets into smaller spatial blocks and solve the optimal assignment problem within each block. The resulting matching is then iteratively refined through local reassignment, yielding an upper approximation of the empirical squared Wasserstein distance.

\end{itemize}
Both metrics are evaluated over independent Monte Carlo runs. We report root mean squared distances for the fixed-$\eps$ experiments and mean squared distances for joint convergence. In particular, with $R$ runs, the full-transport plots show $(R^{-1}\sum_{r=1}^R C_{K,r})^{1/2}$ at fixed $\eps$ and $R^{-1}\sum_{r=1}^R C_{K,r}$ in the joint limit.

\begin{figure}[htbp]
\centering
\makebox[\textwidth][c]{%
    \includegraphics[width=1.1\textwidth]{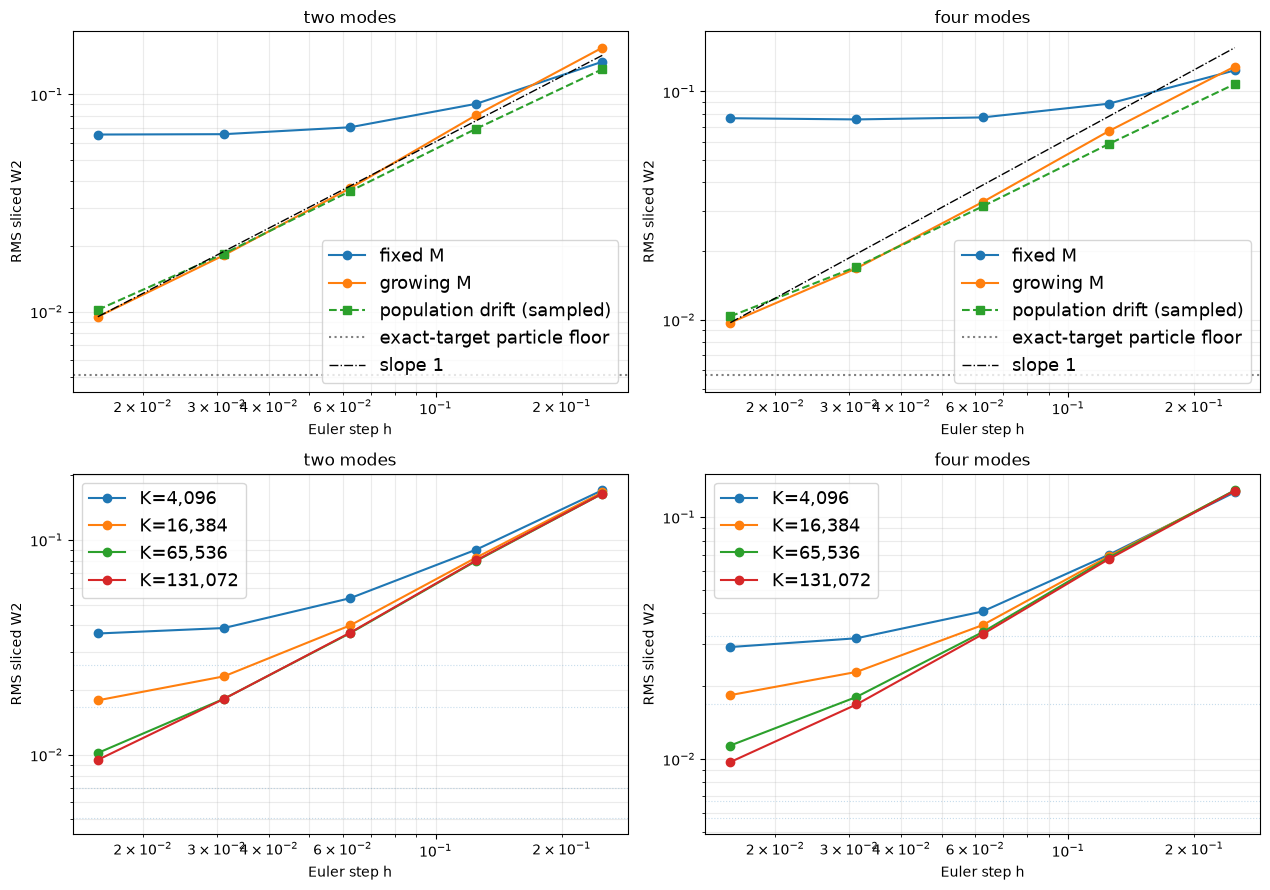}
}
\caption{Fixed-regularization convergence in two dimensions, with $\epsilon=0.15$. Left: two-mode target; right: four-mode target. Top: RMS sliced $W_2$ errors to the continuous regularized target, using 16 directions and $K=2^{17}$, for fixed $M=512$, $M(N)=4N^3$, and population Euler. Bottom: varying $K$ under the cubic training schedule. Squared sliced distances are averaged over eight independent runs before taking the square root. Dotted lines show target-sampling baselines; dash-dotted lines indicate first-order decay.}\label{fig:bi_four_modal_2d}
\end{figure}

We first present the error decay behavior by fixing $\eps=0.15$, and compare sliced $W_2(\nu,\mu^\eps)$ for different choices of $\nu$. We start with using the sliced $W_2$ metric. In Figure \ref{fig:bi_four_modal_2d},  the left two panels present results for Gaussian mixture with two modes while the right two panels show results for Gaussian mixture with four modes. The blue curve is sliced $W_2$ error with $M=512$ and the orange curve stands for $M(N)=4N^3$. Note that theoretically we should have $M\asymp N^5(\log N)^2$, but this scaling is demanding and we use the less restrictive $M \sim \mcal{O}(N^3)$. The green curve uses the population drift while retaining Euler discretization and finite-particle sampling. The gray dashed line stands for the RMS sliced $W_2$ error obtained by sampling directly from the exact regularized target. 

The bottom row shows how the empirical Euler error changes with $K$ under the schedule $M(N)=4N^3$. Larger ensembles reveal a clearer decay trend by reducing the MC floor, which motivates the choice $K=2^{17}$ in the top row. For both targets, the growing-data curves exhibit approximately first-order decay in the sliced metric over the tested range.
 
Note that the sliced $W_2$ error can only provide partial information on the convergence behavior. Thus, we compute approximately $W_2^2(\widehat\nu_{N,K},\widehat\mu_{\epsilon,K})=\min_{\pi\in S_K}\frac{1}{K}\sum_{i=1}^K\|Y_i-Z_{\pi(i)}\|^2$ using an optimal spatial matching algorithm. 
 In this case, the empirical metric study is challenging due to the large Monte Carlo error. That is, as $h$ decreases, the discretization error becomes smaller, but the finite-$K$ sampling error remains which contaminates the convergence analysis. 

\begin{figure}[htbp]
\centering
\makebox[\textwidth][c]{%
    \includegraphics[width=1.1\textwidth]{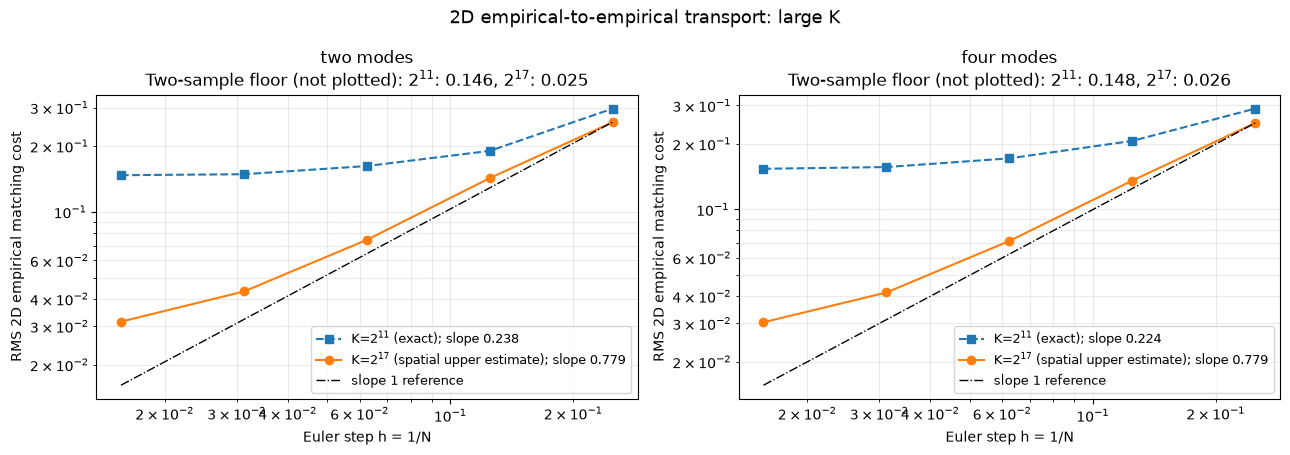}
}
\caption{Full two-dimensional empirical transport at fixed $\epsilon=0.15$, with $M(N)=4N^3$. Left: two-mode target; right: four-mode target. The plotted statistic is the square root of the mean assignment cost over three independent runs, comparing Euler particles with an independent sample from $\mu^\epsilon$. Assignments are optimal for $K=2^{11}$; spatial matching gives upper estimates for $K=2^{17}$. Panel titles report independent two-sample baselines, which are not subtracted.}\label{fig:bi_four_modal_2d_emp}
\end{figure}

In Figure \ref{fig:bi_four_modal_2d_emp}, for both panels, the blue curve stands for the empirical $W_2$ error incurred by using $K=2^{11}$ and the orange curve stands for the case when $K=2^{17}$ is used. The Monte Carlo floor for both cases (two or four mode Gaussian mixture as target distribution) show a much larger value when $K=2^{11}$ which is not picked sufficiently large. 
It is observed in both figures that the convergence is close to order one when $N$ is taken to be small: the discretization error is larger than the Monte Carlo floor. However, as $N$ increases, the fixed MC error cannot be separated and it is close to that of the discretization error. Increasing $K$ from $2^11$ to $2^17$ improves the fitted convergence slopes. The remaining discrepancy from first-order decay can be attributed in part to finite-particle sampling and the approximation of the transport cost.  The main limitation is that computing the $W_2$ error accurately is different in two-dimensional setting. Even when a large sampling size $K$ is used, the MC floor remains. 

\begin{figure}[htbp]
\centering
\makebox[\textwidth][c]{
    \includegraphics[width=1.1\textwidth]{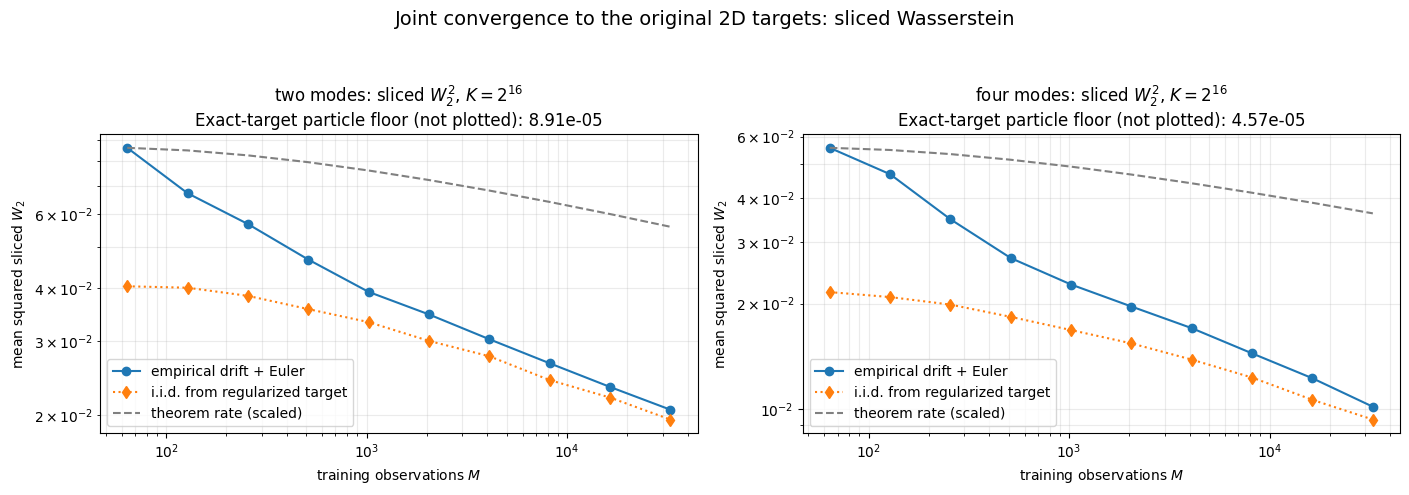}
}
\caption{Joint convergence toward the original two-dimensional targets under \eqref{eq:param_setup}, measured by squared sliced $W_2$. Left: two-mode target; right: four-mode target. Curves show mean errors over eight independent runs for empirical-drift Euler particles (blue) and i.i.d.\ samples from $\mu_{\epsilon_M}$ (orange), both compared with $\mu$, using $K=2^{16}$ particles and 16 projection directions. The gray dashed line shows the theoretical rate $(\log^4(M+1)/M)^{1/6}$, scaled to the first blue point. Panel titles report the exact-target particle-sampling baselines (not plotted).}\label{fig:bi_four_modal_2d_joint1}
\end{figure}

Next, we study the full convergence behavior of Algorithm \ref{alg:sampler} for this two dimensional example. We set
\begin{align}
    \eps_M=c_\eps(\frac{l^4_M}{M})^{\frac{1}{6}}, \quad l_M=\log(M+1), \quad N_M=\lceil \frac{l^2_M}{c_h \eps^2_M} \rceil, h_M=\frac{1}{N_M}. \label{eq:param_setup}
\end{align}
with $c_\eps=0.2$ and $c_h=22$. 
In Figure \ref{fig:bi_four_modal_2d_joint1} for both panels \footnote{The full-transport code uses SciPy's \texttt{linear\_sum\_assignment} on squared Euclidean cost matrices for exact small-ensemble matching.}, the blue curve stands for the sliced $W_2$ error incurred by using the empirical Euler scheme, i.e. the drift is computed via MC sample averaging. The orange curve is the sliced $SW_2(\mu^\eps_{K}, \mu)$ where $\mu^\eps_{K}$ stands for the empirical regularized measure. Lastly, the gray dash line represents the theoretically predicted curve. In both figures, we observe that the empirical decay rate, when choosing all parameter setup according to \eqref{eq:param_setup} demonstrate more rapid convergence compared to the theoretical prediction. The orange curve helps assess the effects of regularization and finite-particle sampling, although it is not a general lower bound on the Euler error.

\begin{figure}[htbp]
\centering
\makebox[\textwidth][c]{%
    \includegraphics[width=1.1\textwidth]{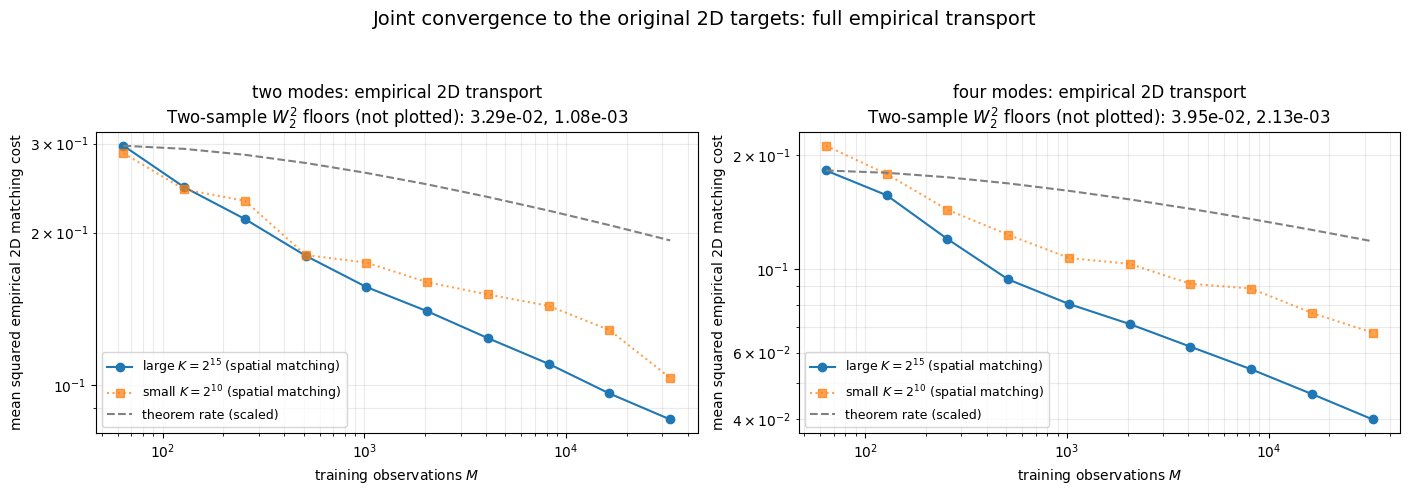}
}
\caption{Joint convergence toward the original two-dimensional targets under \eqref{eq:param_setup}. Left: two-mode target; right: four-mode target. Mean assignment costs over eight independent runs compare Euler particles with independent samples from $\mu$, at $K=2^{10}$ and $K=2^{15}$. Both ensembles use spatial matching, so their costs are upper estimates of empirical $W_2^2$. The gray dashed reference is proportional to $(\log^4(M+1)/M)^{1/6}$, scaled to the first large-$K$ value. Panel titles report independently measured two-sample baselines using the same matching method.}\label{fig:bi_four_modal_2d_joint2}
\end{figure}

Meanwhile, we also test convergence using the full empirical $W_2$ distance, approximated by a spatial matching algorithm. In Figure \ref{fig:bi_four_modal_2d_joint2}, we consider two ensemble sizes, $K=2^{10}$ and $K=2^{15}$, for both Gaussian-mixture examples. As shown in the figure, the mean squared transport cost decreases consistently as $M$ increases, with the larger particle ensemble exhibiting a clearer convergence trend due to its smaller Monte Carlo sampling error. The observed decay is faster than the scaled theoretical upper-bound rate over the tested range, providing further numerical evidence of convergence toward the original target distribution $\mu$. We note that the spatial matching algorithm yields an upper approximation of the exact empirical $W_2^2$. For both targets, the observed error decays faster than the theoretical upper bound over the tested range of $M$. This suggests that the bound is conservative for these examples, although finite-particle and matching errors prevent us from identifying a sharper asymptotic rate.

\newpage
\section{Conclusion and future work}\label{sec:conclusion}

In this work, we establish quantitative convergence guarantees for a training-free Schr\"odinger--F\"ollmer sampler based on a single fixed dataset under regularity and moment assumptions that allow target distributions with unbounded support. For a fixed regularization parameter, we establish first-order convergence in the Euler step size when the sample size $M$ is scaled appropriately. We further prove convergence to the original target distribution $\mu$ by jointly controlling the statistical, regularization, and time-discretization errors. Numerical experiments support the theoretical findings, while also suggesting that the error bounds for convergence to the original target may be conservative. Future work will focus on sharpening these estimates to better capture the observed convergence behavior and potentially improve the theoretical rates.

\section*{Declaration of generative AI use}
During the preparation of this manuscript, the author used ChatGPT (OpenAI) to assist with language editing, mathematical discussions for Lemma \ref{lem:transport} and Lemma \ref{lem:entropy}, and code validation in section 4.2. The author has reviewed and verified the resulting content and assumes full responsibility for the mathematical arguments, numerical results, and all other content of the manuscript.

\nocite{pooladianNilesWeed2025}
\bibliographystyle{amsplain}
\bibliography{references}

@book{villani2009optimal,
  author    = {Villani, C{\'e}dric},
  title     = {Optimal Transport: Old and New},
  series    = {Grundlehren der mathematischen Wissenschaften},
  volume    = {338},
  publisher = {Springer},
  address   = {Berlin, Heidelberg},
  year      = {2009},
  doi       = {10.1007/978-3-540-71050-9}
}

@article{sun2026ensemble,
  author  = {Sun, Hui},
  title   = {The Ensemble {Schr{\"o}dinger} Bridge Filter for Nonlinear Data Assimilation},
  journal = {Foundations of Data Science},
  year    = {2026},
  doi     = {10.3934/fods.2026027},
  url     = {https://doi.org/10.3934/fods.2026027}
}

@article{lehec2013entropy,
  author  = {Lehec, Joseph},
  title   = {Representation Formula for the Entropy and
             Functional Inequalities},
  journal = {Annales de l'Institut Henri Poincar{\'e},
             Probabilit{\'e}s et Statistiques},
  volume  = {49},
  number  = {3},
  pages   = {885--899},
  year    = {2013},
  doi     = {10.1214/11-AIHP464}
}

@article{eldanMikulincer2020,
  author  = {Eldan, Ronen and Mikulincer, Dan},
  title   = {Stability of the {Shannon--Stam} Inequality
             via the {F{\"o}llmer} Process},
  journal = {Probability Theory and Related Fields},
  volume  = {177},
  number  = {3--4},
  pages   = {891--922},
  year    = {2020},
  doi     = {10.1007/s00440-020-00967-w}
}

@article{pooladianNilesWeed2025,
  author  = {Pooladian, Aram-Alexandre and Niles-Weed, Jonathan},
  title   = {Plug-in Estimation of {Schr\"odinger} Bridges},
  journal = {SIAM Journal on Mathematics of Data Science},
  year    = {2025},
  volume  = {7},
  number  = {3},
  pages   = {1315--1336},
  doi     = {10.1137/24M1687340},
  url     = {https://doi.org/10.1137/24M1687340}
}

@misc{linWangZhang2026,
  author        = {Lin, Haotian and Wang, Xiaojie and Zhang, Xiaoyan},
  title         = {Accelerated {Schr{\"o}dinger--F{\"o}llmer} Samplers},
  year          = {2026},
  eprint        = {2605.26800},
  archivePrefix = {arXiv},
  url           = {https://arxiv.org/abs/2605.26800}
}

@inproceedings{chenChewiEtAl2023,
  title={Sampling Is as Easy as Learning the Score: Theory for Diffusion Models with Minimal Data Assumptions},
  author={Chen, Sitan and Chewi, Sinho and Li, Jerry and Li, Yuanzhi and Salim, Adil and Zhang, Anru R.},
  booktitle={International Conference on Learning Representations},
  year={2023},
  eprint={2209.11215},
  archivePrefix={arXiv},
  url={https://arxiv.org/abs/2209.11215}
}

@misc{pham1,
  author = {Hamdouche, Mohamed and Henry-Labord\`ere, Pierre and Pham, Huy\^en},
  title = {Generative Modeling for Time Series via {Schr\"odinger} Bridge},
  year = {2023},
  note = {arXiv:2304.05093; \url{https://arxiv.org/abs/2304.05093}}
}

@misc{sb1,
  author = {Bernton, Espen and Heng, Jeremy and Doucet, Arnaud and Jacob, Pierre E.},
  title = {{Schr\"odinger} Bridge Samplers},
  year = {2019},
  note = {arXiv:1912.13170; \url{https://arxiv.org/abs/1912.13170}}
}

@inproceedings{sb2,
  author = {De Bortoli, Valentin and Thornton, James and Heng, Jeremy and Doucet, Arnaud},
  title = {Diffusion {Schr\"odinger} Bridge with Applications to Score-Based Generative Modeling},
  booktitle = {Advances in Neural Information Processing Systems},
  volume = {34},
  pages = {17695--17709},
  year = {2021},
  note = {arXiv:2106.01357}
}

@misc{sb3,
  author = {Chen, Tianrong and Liu, Guan-Horng and Theodorou, Evangelos A.},
  title = {Likelihood Training of {Schr\"odinger} Bridge Using Forward-Backward {SDE}s Theory},
  year = {2023},
  note = {arXiv:2110.11291; \url{https://arxiv.org/abs/2110.11291}}
}

@misc{sb4,
  author = {Shi, Yuyang and De Bortoli, Valentin and Campbell, Andrew and Doucet, Arnaud},
  title = {Diffusion {Schr\"odinger} Bridge Matching},
  year = {2023},
  note = {arXiv:2303.16852; \url{https://arxiv.org/abs/2303.16852}}
}

@article{sb8,
  author = {Dai Pra, Paolo},
  title = {A Stochastic Control Approach to Reciprocal Diffusion Processes},
  journal = {Applied Mathematics and Optimization},
  volume = {23},
  number = {1},
  pages = {313--329},
  year = {1991},
  doi = {10.1007/BF01442404}
}

@inproceedings{sb9,
  author = {Wang, Guanjie and Jiao, Yuling and Xu, Qian and Wang, Yixin and Yang, Can},
  title = {Deep Generative Learning via {Schr\"odinger} Bridge},
  booktitle = {Proceedings of the 38th International Conference on Machine Learning},
  series = {Proceedings of Machine Learning Research},
  volume = {139},
  year = {2021},
  note = {\url{https://proceedings.mlr.press/v139/wang21l/wang21l.pdf}}
}

@misc{sb10,
  author = {Huang, Hanwen},
  title = {One-Step Data-Driven Generative Model via {Schr\"odinger} Bridge},
  year = {2024},
  note = {arXiv:2405.12453; \url{https://arxiv.org/abs/2405.12453}}
}

@misc{sb11,
  author = {Huang, Hanwen},
  title = {{Schr\"odinger} Bridge Based Deep Conditional Generative Learning},
  year = {2024},
  note = {arXiv:2409.17294; \url{https://arxiv.org/abs/2409.17294}}
}

@article{sb12,
  author = {Chen, Yongxin and Georgiou, Tryphon T. and Pavon, Michele},
  title = {Optimal Transport in Systems and Control},
  journal = {Annual Review of Control, Robotics, and Autonomous Systems},
  volume = {4},
  pages = {89--113},
  year = {2021}
}

@article{sb13,
  author = {Huang, Jian and Jiao, Yuling and Kang, Lican and Liao, Xu and Liu, Jin and Liu, Yanyan},
  title = {{Schr\"odinger--F\"ollmer} Sampler},
  journal = {IEEE Transactions on Information Theory},
  year = {2025},
  doi = {10.1109/TIT.2024.3522494}
}

@article{sb14,
  author = {Jiao, Yuling and Kang, Lican and Liu, Yanyan and Zhou, Youzhou},
  title = {Convergence Analysis of {Schr\"odinger--F\"ollmer} Samplers without Convexity},
  journal = {Science China Mathematics},
  year = {2026},
  volume = {69},
  doi = {10.1007/s11425-025-2606-9},
  note = {Earlier version: arXiv:2107.04766}
}

@article{pavon1,
  author = {Pavon, Michele},
  title = {Stochastic Control and Nonequilibrium Thermodynamical Systems},
  journal = {Applied Mathematics and Optimization},
  volume = {19},
  number = {1},
  pages = {187--202},
  year = {1989}
}

@article{leonard1,
  author = {L{\'e}onard, Christian},
  title = {A Survey of the {Schr\"odinger} Problem and Some of Its Connections with Optimal Transport},
  journal = {Discrete and Continuous Dynamical Systems},
  volume = {34},
  number = {4},
  pages = {1533--1574},
  year = {2014}
}

\appendix
\begin{table}[htbp]
\centering
\caption{Summary of the main notation used in the convergence analysis.}
\label{tab:notation}
\footnotesize
\renewcommand{\arraystretch}{1.15}
\begin{tabularx}{\textwidth}{@{}p{0.27\textwidth}X@{}}
\toprule
\textbf{Notation} & \textbf{Definition} \\
\midrule
\multicolumn{2}{@{}l}{\textit{Target distribution and regularization}}\\
\addlinespace[2pt]
$\mu$ & Original target probability distribution on $\mathbb R^d$.\\
$\mu_G$ & Standard Gaussian measure $\mathcal N(0,I_d)$ on $\mathbb R^d$.\\
$p,\varphi$ & Lebesgue densities of $\mu$ and $\mu_G$, respectively.\\
$g=p/\varphi$ & Density ratio of the original target relative to $\mu_G$.\\
$\epsilon$ & Regularization parameter, with $0<\epsilon<1$.\\
$\mu^\epsilon$ & Regularized target distribution $(1-\epsilon)\mu+\epsilon\mu_G$.\\
$g_\epsilon$ & Density ratio $d\mu^\epsilon/d\mu_G=\epsilon+(1-\epsilon)g$.\\
$P_s$ & Gaussian heat semigroup, $P_sf(x)=\mathbb E[f(x+\sqrt{s}G)]$, where $G\sim\mu_G$.\\
$H_\epsilon(t,x)$ & Heat-semigroup potential $P_{1-t}g_\epsilon(x)$.\\
\midrule
\multicolumn{2}{@{}l}{\textit{Data, drift functions, and discretization}}\\
\addlinespace[2pt]
$\mathcal D=(Z_1,\ldots,Z_M)$ & Fixed training dataset, with $Z_i\overset{\mathrm{iid}}{\sim}\mu$.\\
$M$ & Number of observations in the training dataset.\\
$k_s(z,x)$ & Normalized kernel $s^{-d/2}\exp\{-|z-x|^2/(2s)+|z|^2/2\}$.\\
$b_\epsilon(t,x)$ & Population drift $\nabla\log H_\epsilon(t,x)$.\\
$\widehat b_{\epsilon,\mathcal D}(t,x)$ & Empirical drift estimated from the same fixed dataset $\mathcal D$.\\
\midrule
\multicolumn{2}{@{}l}{\textit{Stochastic processes and numerical approximations}}\\
\addlinespace[2pt]
$X_t^\epsilon$ & Exact F\"ollmer diffusion satisfying $dX_t^\epsilon=b_\epsilon(t,X_t^\epsilon)\,dt+dW_t$.\\
$U_n$ & Population Euler approximation using the exact drift $b_\epsilon$.\\
$Y_n$ & Empirical Euler approximation using $\widehat b_{\epsilon,\mathcal D}$.\\
$\bar Y_t$ & Continuous Euler interpolation of $Y_n$, with drift frozen at each $t_n$.\\
\midrule
\multicolumn{2}{@{}l}{\textit{Probability measures and path laws}}\\
\addlinespace[2pt]
$\rho^{\epsilon,h}$ & Terminal population Euler law $\mathcal L(U_N)$.\\
$\nu_{\mathcal D}^{\epsilon,h}$ & Conditional empirical Euler law $\mathcal L(Y_N\mid\mathcal D)$.\\
$\bP^E$ & Joint law of the population Euler chain $(U_0,\ldots,U_N)$.\\
$\bQ_{\mathcal D}^E$ & Conditional joint law of the empirical Euler chain $(Y_0,\ldots,Y_N)$ given $\mathcal D$.\\
$\bP_\epsilon$ & Continuous path law of the exact F\"ollmer diffusion $X^\epsilon$.\\
$\bQ_{\mathcal D}$ & Conditional continuous path law of the interpolation $\bar Y$ given $\mathcal D$.\\
$\bW$ & Wiener measure on $C([0,1];\mathbb R^d)$.\\
$\mathbb E_{\mathcal D}$ & Expectation with respect to the random training dataset.\\
\midrule
\multicolumn{2}{@{}l}{\textit{Moments, constants, and error metrics}}\\
\addlinespace[2pt]
$m_2,m_4$ & Second and fourth moments of $\mu$, respectively.\\
$A_\mu$ & Exponential moment $\mathbb E_\mu[\exp(|Z|^2/2)]$.\\
$A_\epsilon$ & Constant $(1-\epsilon)L$ from the self-bounding gradient estimate.\\
$B_\epsilon,K_\epsilon$ & Uniform drift bound and spatial Lipschitz constant of $b_\epsilon$.\\
$W_2(P,Q)$ & Wasserstein distance of order two between probability measures $P,Q$.\\
$\KL(P\|Q)$ & Relative entropy of $P$ with respect to $Q$.\\
\bottomrule
\end{tabularx}
\end{table}

\end{document}